\documentclass[conference]{IEEEtran}
\IEEEoverridecommandlockouts
\usepackage{cite}
\usepackage{amsmath,amssymb,amsfonts}

\usepackage{amsthm}
\newtheorem{proposition}{Proposition}
\usepackage{booktabs,multirow,array}
\newcolumntype{L}[1]{>{\raggedright\arraybackslash}p{#1}}
\usepackage{algorithm}
\usepackage{algpseudocode}

\usepackage{graphicx}
\usepackage{textcomp}
\usepackage[T1]{fontenc}
\usepackage[utf8]{inputenc}
\usepackage{xcolor}
\usepackage{tikz}
\usetikzlibrary{arrows.meta,positioning,shapes.geometric}
\usepackage{pgfplots}
\pgfplotsset{compat=1.18}
\usepackage{float}
\usepackage{url}
\usepackage{xurl}
\usepackage{microtype}
\usepackage[hidelinks,breaklinks]{hyperref}


\newcommand{\tabnote}[1]{\par\vspace{3pt}\parbox{\linewidth}{\footnotesize #1}}

\begin{document}

\title{Deterministic Verification of Language-Model Incident Reports in Video Analytics}

\author{\IEEEauthorblockN{Dmytro Babarytskyi}
\IEEEauthorblockA{\textit{Kharkiv National University of}\\
\textit{Radio Electronics}\\
Kharkiv, Ukraine\\
dmytro.babarytskyi@nure.ua\\
ORCID: 0009-0009-3614-9601}
\and
\IEEEauthorblockN{Valerii Ivanov}
\IEEEauthorblockA{\textit{Kharkiv National University of}\\
\textit{Radio Electronics}\\
Kharkiv, Ukraine\\
valeriy.ivanov@nure.ua\\
ORCID: 0000-0002-6419-3759}
\and
\IEEEauthorblockN{Oleksandr Babarytskyi}
\IEEEauthorblockA{\textit{Military Law Institute, Yaroslav}\\
\textit{Mudryi National Law University}\\
Kharkiv, Ukraine\\
aleksandr.babaritskiy@ukr.net\\
ORCID: 0000-0002-1690-1837}
}

\maketitle

\begin{abstract}
Language models increasingly turn the events detected by video analytics into written reports, but they can state events
that never occurred. This paper presents a framework in which every statement of an incident report is checked against
recorded data. A detector and a tracker turn video into a structured event log, a language model writes the report as claims
that cite a track and a time interval, and a deterministic two-sided verifier removes unsupported claims, replaces sentences
that do not state their claim and adds omitted facts. The contribution to artificial intelligence is the verifier: for any
model output and any well-formed log, the final report is proven to state every fact of the log exactly once and nothing else,
in sentences tied to the cited evidence. The engineering application is the monitoring of helmets and
high-visibility vests, evaluated on a public benchmark of 36 clips with 104 incidents. With a perfect log, three open
models make 7--24\% false claims before verification and none after it. With a detected log, verification lowers
false claims from 32--39\% to 27\%, the error of the perception stage. The guarantee held for 12\,000 damaged model outputs, and a log of 10\,000 entries is verified in under a second. For an
operator's question, the model writes a request that code evaluates. Two of the models then answer 87--90\% of 299 questions exactly, against 52--56\% when they select the facts themselves.
Delivering alarms as 10-s clips instead of single frames cuts false missing-helmet alarms by 96\%.
\end{abstract}


\section{Introduction}

Cameras produce far more video than people can watch, and the value of video analytics lies in turning this video into
information on which someone can act. A detector answers a question per frame (``is there a head without a helmet in
this image?''). A site manager, a dispatcher or an auditor needs an answer per person and per event: who, where, when
and for how long. The path from one to the other has four steps: objects are detected, detections are linked into
tracks, observations over time are combined into events, and the events are communicated as a report.

Language models are now being added to the last step, where a vision-language model (VLM) or a large language model
(LLM) writes the report~\cite{sriram2026passive,wang2025siteshield,chen2025inspectors}. This makes the output readable,
but it also introduces a new failure mode: the report may state things that did not happen. A report that names the wrong
person or invents an event undermines trust in every other statement. Existing work checks generated text
with another language model or with a human reviewer~\cite{sriram2026passive,kamelhar2026gsar,wu2026monitorvlm}. A second model
can itself be wrong, and neither check guarantees that the report agrees with the data.

This paper addresses the problem of transforming video into reports whose statements can be checked. We propose an information technology, that is, a chain of data models and algorithms from video to text, in which a structured event log is the only source of facts. Every claim of the report must cite evidence that exists in the log, namely
a camera, track identifiers and, for events, a time interval. A verifier written in ordinary code checks each claim against the log. A claim
that the log does not support is dropped and counted, a sentence that does not state its claim is replaced by one written from the claim's fields, and every logged fact that the report omits is added. The errors of the language model are thereby separated
from those of perception: the former are removed, and the latter remain in the log, where they can be measured.

The framework is intended for systems in which a language model already writes the report, and makes its output safe to use. We apply it to personal protective equipment (PPE), that is, to people without a helmet or a high-visibility vest. This application
is demanding for all four steps, since equipment is small in the image, violations last seconds, and false
alarms are costly because operators flooded with them learn to ignore them~\cite{sendelbach2013alarm}. The
experiments answer six research questions:
\begin{enumerate}
  \item[RQ1.] How many false claims do language models make when the event log is perfect, and does the verifier remove more
        of them than a language-model judge?
  \item[RQ2.] What errors remain in the report when the event log comes from real detectors?
  \item[RQ3.] Does the guarantee hold for malformed and misleading model output, and how does the cost of verification grow with
        the log?
  \item[RQ4.] What has to change for a new type of event?
  \item[RQ5.] Can the verified model answer an operator's question, for which only a part of the log is relevant?
  \item[RQ6.] How accurate is the event log itself, and what does the system cost to operate?
\end{enumerate}

The contributions of this paper are:
\begin{enumerate}
  \item an information model and an architecture for verified reporting from video, in which an event log and typed,
        track-cited claims separate perception, text generation and verification (Section~\ref{sec:model});
  \item a two-sided deterministic verifier with a proof that, for any model output, the final report states the facts of the log, all of them and nothing else (Proposition~\ref{prop:guarantee}), and an indexed implementation whose cost is near-linear in the size of the log (Section~\ref{sec:alg});
  \item an extension of the verifier to an operator's questions, in which the model states its reading of the question as a request and code selects the facts, so that the answer is complete with respect to the request (Section~\ref{sec:request});
  \item an evaluation with three open language models (3.8--14B parameters) on a perfect and on a detected event log,
        with comparisons against language-model judges and a VLM that reports directly from frames, tests with
        contradictory, embellished and damaged output, logs of up to 10\,000 entries, a further event type, and 299 operator questions;
  \item an event-level evaluation of the perception stage for PPE, covering temporal confirmation, delivery of alarms as short clips and operating
        cost, on a public benchmark (36 clips, 131 tracked people) with track-level labels.
\end{enumerate}

\section{Related Work}

\subsection{Verification of generated text}
Hallucination in generated text is surveyed
in~\cite{ji2023hallucination}; for vision-language models it is measured as objects mentioned but
absent~\cite{rohrbach2018chair,li2023pope}. Data-to-text generation from structured records, the closest ancestor of a
report written from an event log, has long struggled with statements the records do not
support~\cite{wiseman2017rotowire,dhingra2019parent,chen2020logicnlg}. Attribution can be
measured~\cite{rashkin2023ais}, and generated text can be asked to cite its sources~\cite{gao2023alce}. Self-checking
methods~\cite{manakul2023selfcheck,dhuliawala2024cove}, tool- and retrieval-based
verifiers~\cite{chern2023factool,gao2023rarr}, natural language inference~\cite{dusek2020nli} and LLM
judges~\cite{zheng2023judge,kamelhar2026gsar} check text with another model, without a guarantee. FActScore splits long
text into atomic facts and measures the fraction supported by a knowledge source~\cite{min2023factscore}; our
claim-level metrics follow the same idea, with an exact support check.

\subsection{Control of generation}
Constrained decoding can force the output into a given schema~\cite{willard2023outlines}, but
not make its content true. Programmable guardrails constrain what a language model may say through
rules~\cite{rebedea2023nemo}. Lin et al.\ find a minimal part of the input that reproduces a model's answer~\cite{lin2026blip}. The work closest to
ours in intent is claim-locked reporting, which fixes the source, numbers and direction of each statistical claim before the
model writes connective prose~\cite{fan2026claimlocked}. We place the control after generation: the model writes freely, and any output, including one that ignores the instructions, is brought into agreement with the log.

\subsection{Verification by code or solver}
Three recent methods check generated text without a second language model. Proof-Carrying Numbers binds each number of an
answer to a structured claim and marks it as verified by a deterministic policy, with proofs that a verified mark is justified~\cite{solatorio2025pcn}; numbers that
fail stay in the text without the mark. VeriFin grounds the operands of a financial claim in filed data and lets a solver accept or reject the computed value~\cite{hall2026verifin}.
Sigloch and Benzm\"uller compare generated damage-assessment reports with their source in both directions, by rules and by text similarity, and pass the differences to an expert~\cite{sigloch2026neuro}.
These methods label or reject statements. Ours returns a corrected report: it also restores the facts that the model omitted, its evidence consists of tracks and time intervals, and the
guarantee covers the report as a whole.

\subsection{Questions to structured data}
Text-to-SQL systems translate a question into a database query~\cite{yu2018spider}, and program-aided models write code whose execution gives the answer~\cite{gao2023pal}. For video, VOCAL-UDF turns a question into a query over
detected objects and generates missing predicates~\cite{zhang2024vocaludf}. We use the same division of work, with a small filter language instead of SQL or program code. Its result is a set of logged facts, to which the verifier then fits the sentences of the model.

\subsection{Language models for surveillance and safety video}
Sriram et al.\ combine YOLO11, SAM~3 and Qwen3-VL-8B in three
prompting passes (generator, discriminator, reconciler) and produce reports that refer to worker identifiers and
timestamps; the reconciliation is itself a prompt, and there is no quantitative hallucination
measure~\cite{sriram2026passive}. MRVS produces event cards for robot video, checking detections with a yes/no VLM
query~\cite{zhou2026mrvs}. MonitorVLM-v2 classifies safety rules per short segment with a person gate but without a
tracker~\cite{wu2026monitorvlm}. Benschop et al.\ evaluate VLM descriptions of surveillance video, including false
positives on normal footage~\cite{benschop2025evaluation}; Mumcu et al.\ use multimodal language-model descriptions of
tracked objects as features for anomaly detection~\cite{mumcu2025leveraging}, and LAVAD and Holmes-VAD explain video
anomalies with language models~\cite{zanella2024lavad,zhang2024holmesvad}. Report generation from still images with
retrieval or VLMs is studied in~\cite{wang2025siteshield,chen2025inspectors}. Video language models trained for temporal
grounding answer with timestamps~\cite{ren2024timechat,huang2024vtimellm}, but not with the identity of a tracked
person.

\subsection{Tracking and event processing}
ByteTrack associates every detection box, including low-confidence ones, and is a
common choice for real-time multi-object tracking~\cite{zhang2022bytetrack}; DeepSORT adds an appearance
embedding~\cite{wojke2017deepsort}, and OC-SORT and BoT-SORT improve motion modelling and camera-motion
compensation~\cite{cao2023ocsort,aharon2022botsort}. We use ByteTrack because it needs no re-identification model and
runs in under a millisecond per frame. Practical systems often wait for several consecutive frames before raising an
alarm; the effect of such confirmation on incidents found and alarms per hour has not been measured for PPE. Event-level precision and
recall for time series, where a detection is credited per overlapped range, are formalised in~\cite{tatbul2018range}.

\subsection{PPE detection}
Computer vision for construction safety is reviewed in~\cite{fang2020cvsafety}. Early work
detected missing hard hats with two-stage detectors on far-field surveillance video~\cite{fang2018detecting}; later work
moved to one-stage real-time detectors and added vests and other equipment~\cite{nath2020deep}, relations between the
person and the equipment~\cite{park2015hardhat,xiong2021pose,chen2021improper}, and recognition of unsafe behaviour in
video~\cite{ding2018hybrid}. Workers have been tracked in video~\cite{park2012worker}, helmet wearing has been followed with
StrongSORT~\cite{li2023strongsort}, compliance has been linked to a person by re-identification~\cite{cheng2022reid}, and PPE compliance has been classified in video footage~\cite{haliluddin2026ppe}. Public image datasets include
GDUT-HWD~\cite{wu2019gdut}, CHV~\cite{wang2021fast}, Hard Hat Workers~\cite{hardhatworkers}, the HardHat-Vest
set~\cite{hardhatvest} and SH17~\cite{ahmad2024sh17}. These datasets are image-level; we found no public PPE video dataset
with track identities, which is why we built one (Section~\ref{sec:data}). Detection
transformers~\cite{carion2020detr} have recently become competitive in real time; RF-DETR combines a pre-trained backbone
with weight-sharing neural architecture search~\cite{robinson2025rfdetr}.

\subsection{Position of this work}
Table~\ref{tab:related} compares the main ways of producing and checking a report. We
do not propose a new detector or tracker. Our subject is the controlled transition from the results of video analytics to
text. To our knowledge, no published video analytics system verifies the claims of a generated report against tracking data
by code or reports a hallucination rate.

\begin{table*}[!t]
\centering
\caption{Ways of Producing and Checking a Report}
\label{tab:related}
\footnotesize
\begin{tabular}{L{0.27\linewidth}L{0.21\linewidth}L{0.19\linewidth}L{0.21\linewidth}}
\toprule
Approach & Source of facts & Checked by & What is ensured \\
\midrule
VLM report from video~\cite{sriram2026passive,zhou2026mrvs} & video frames, detections & prompts to a model & no guarantee \\
LLM judge~\cite{zheng2023judge,kamelhar2026gsar} & given evidence & language model & no guarantee \\
Constrained decoding~\cite{willard2023outlines} & -- & grammar & form of the output \\
Claim-locked reporting~\cite{fan2026claimlocked} & statistical results & claims fixed before writing & numbers and direction of claims \\
Proof-carrying numbers~\cite{solatorio2025pcn} & database claims & code, at display & marked numbers are supported \\
Solver-based checking~\cite{hall2026verifin} & financial filings & solver, after writing & no unsupported value accepted (measured) \\
Two-way comparison~\cite{sigloch2026neuro} & source documents & rules, text similarity, expert & differences are shown \\
This work & event log with tracks and times & code, after writing & no unsupported claim, no omitted fact \\
\bottomrule
\end{tabular}
\tabnote{Properties are those described in the cited papers.}
\end{table*}

\section{Information Model and Architecture}\label{sec:model}

\subsection{Transformation of information}

The framework transforms video $V$ into a verified report $R_v$ through intermediate objects, each of which is stored
and can be inspected:
\begin{equation}\label{eq:chain}
V \xrightarrow{\;f_{\mathrm{det}}\;} D \xrightarrow{\;f_{\mathrm{trk}}\;} T \xrightarrow{\;f_{\mathrm{ev}}\;} L
\xrightarrow{\;G\;} R \xrightarrow{\;\Phi(\cdot,\,L)\;} R_v ,
\end{equation}
where $D$ are detections, $T$ tracks, $L$ the event log, $G$ the language model, $R$ its answer and $\Phi$ the verifier.
Only $f_{\mathrm{det}}$ and $G$ are learned models. The event log is the interface between perception and reporting: $G$ sees only $L$, and $\Phi$ checks $R$
only against $L$. The verified report should have four properties:
\begin{itemize}
  \item \emph{soundness}: every claim is supported by the event log;
  \item \emph{completeness}: every logged fact is reported;
  \item \emph{traceability}: every sentence cites the tracks and, for events, the interval on which it rests;
  \item \emph{reproducibility}: the same answer and the same log always give the same verified report.
\end{itemize}
These properties are relative to $L$. Whether $L$ agrees with the video is a separate question, answered by the
evaluation of the perception stage.

\subsection{Architecture}

\begin{figure*}[!t]
\centering
\begin{tikzpicture}[
  node distance=4mm and 5mm,
  box/.style={draw, rounded corners=2pt, align=center, font=\small, minimum height=11mm, text width=22mm, fill=#1},
  box/.default=white, >={Stealth[length=2mm]}, lab/.style={font=\scriptsize\itshape}]
\node[box=gray!10] (vid) {Video $V$\\(cameras, files)};
\node[box=blue!8, right=of vid] (det) {Detection $f_{\mathrm{det}}$\\people, equipment};
\node[box=blue!8, right=of det] (trk) {Tracking $f_{\mathrm{trk}}$\\tracks of people};
\node[box=blue!8, right=of trk] (ev) {Event layer $f_{\mathrm{ev}}$\\states, confirmed events};
\node[box=yellow!25, below=11mm of ev, very thick] (log) {\textbf{Event log $L$}\\tracks, events, protected intervals};
\node[box=orange!12, left=of log] (llm) {Report model $G$\\typed claims with sentences};
\node[box=green!12, left=of llm] (ver) {Verifier $\Phi$\\check, rewrite, complete};
\node[box=gray!10, left=of ver] (out) {Verified report $R_v$\\sentences with evidence};
\draw[->] (vid) -- (det); \draw[->] (det) -- (trk); \draw[->] (trk) -- (ev); \draw[->] (ev) -- (log);
\draw[->] (log) -- (llm); \draw[->] (llm) -- (ver); \draw[->] (ver) -- (out);
\draw[->, dashed] (log.south) -- ++(0,-4mm) -| node[lab, pos=0.25, below]{the only source of facts} (ver.south);
\end{tikzpicture}
\caption{Architecture of the framework. Perception (blue) writes the event log; the report model reads only the log, and the verifier checks its claims against the log.}
\label{fig:pipeline}
\end{figure*}
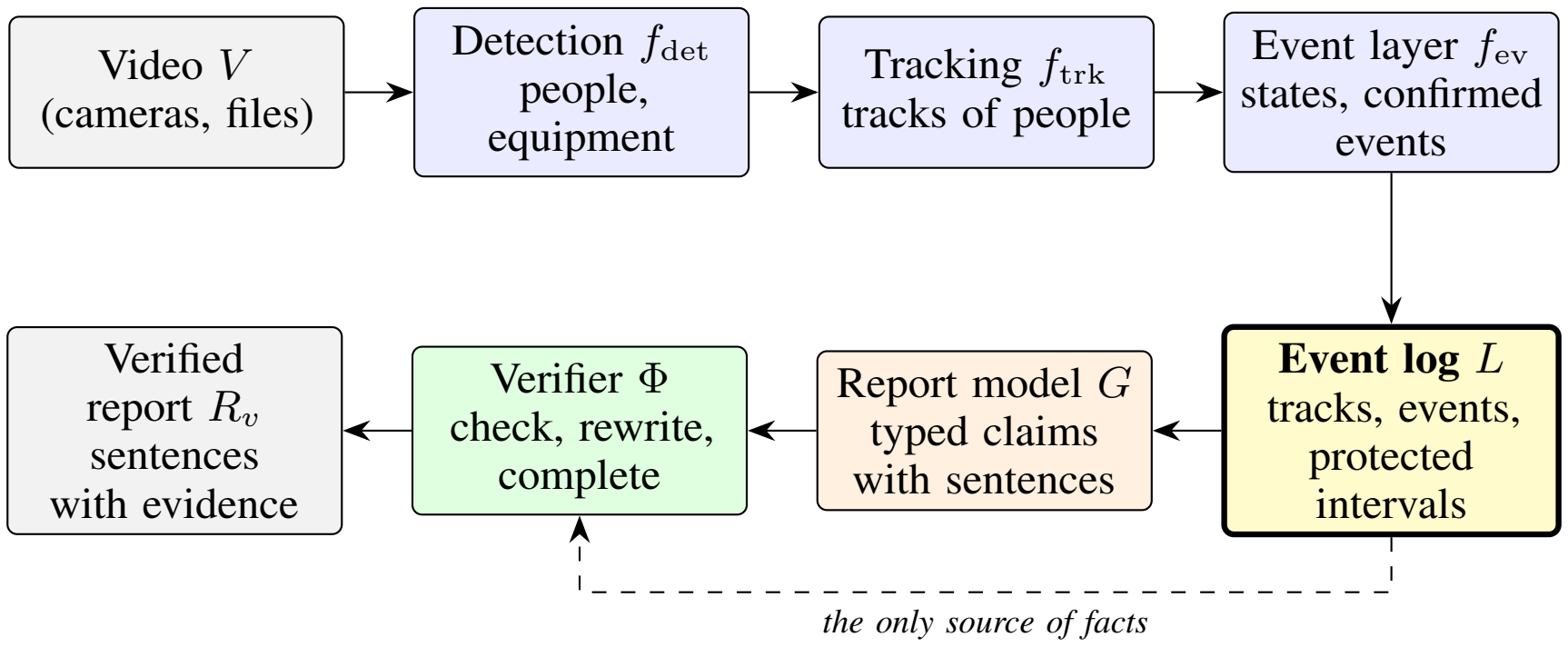

Fig.~\ref{fig:pipeline} shows the architecture and Table~\ref{tab:modules} the modules with their inputs and outputs. The modules
exchange data as JSON objects, so a module can be replaced without changes to the others: the experiments use three detectors, three report models
and two sets of event types with the same verifier. All modules of the table are implemented and evaluated in
this paper.

\begin{table*}[!t]
\centering
\caption{Modules of the Implemented System}
\label{tab:modules}
\footnotesize
\begin{tabular}{L{0.15\linewidth}L{0.21\linewidth}L{0.27\linewidth}L{0.25\linewidth}}
\toprule
Module & Input & Output & Implementation \\
\midrule
Detection & video frames & boxes with class and confidence & RF-DETR or YOLO11 on a GPU \\
Tracking & person boxes & tracks & ByteTrack \\
Event layer & tracks, equipment boxes & event log & Algorithm~\ref{alg:event}, Python \\
Report model & event log & typed claims with sentences & open LLM on a GPU \\
Verifier & claims, event log & verified report, list of dropped claims with reasons & Algorithm~\ref{alg:verify}, Python \\
Presentation & verified report & sentences with evidence tags; alarm clips & Fig.~\ref{fig:operator}, Section~\ref{sec:deploy} \\
\bottomrule
\end{tabular}
\end{table*}

\subsection{Event log and claims}

Let $K$ be the set of cameras and $\Theta$ the set of event types. The event log of a report unit (one camera or several) is
\begin{equation}
\begin{aligned}
&L=(T,E,P),\quad T\subset K\times\mathbb{N}\times\mathbb{I},\\
&E\subset K\times\mathbb{N}\times\Theta\times\mathbb{I},\quad P\subset K\times\mathbb{N}\times\mathbb{I},
\end{aligned}
\end{equation}
where $\mathbb{I}$ is the set of time intervals $[a,b]$, $T$ holds the tracks with their time spans, $E$ the events of a track with type and
bounds, and $P$ the \emph{protected intervals}, in which a person was seen with all required equipment. Protected intervals are positive evidence of compliance: the absence of a logged violation can also mean
that the equipment was not visible.

A claim is a tuple $c=(\kappa,k,\mathbf{e},s)$ of a kind $\kappa$, a camera $k$, evidence $\mathbf{e}$ and a sentence $s$. There are three
kinds: a \emph{violation} (event) claim cites a track, a type and an interval, a \emph{compliant} claim a track and an
interval, and a \emph{count} claim a type, the list of tracks and their number. Table~\ref{tab:schema} lists the fields, and
Fig.~\ref{fig:json} shows a log with two claims. Each claim states one fact, so it can be checked on its own.

A log is \emph{well formed} if camera names and track numbers are unique, every event and protected interval cites a track listed in $T$ for its camera, all bounds are
finite with $a\le b$, and all event types belong to $\Theta$. The event layer produces such logs, and the verifier refuses any other.

An event type is described by one schema entry. It says whether the event is the absence of a required item (no helmet) or something that happens (a person enters a zone), and lists the
names of the item or the verb phrases that state the event. The set of items that a compliant claim must name follows from the entries. No other part of the verifier depends on the type.

\begin{table*}[!t]
\centering
\caption{Fields of the Event Log and of the Claims}
\label{tab:schema}
\footnotesize
\begin{tabular}{L{0.17\linewidth}L{0.31\linewidth}L{0.42\linewidth}}
\toprule
Object & Field & Type and meaning \\
\midrule
Log: track & \texttt{track}, \texttt{from\_s}, \texttt{to\_s} & integer; numbers: time span of the track \\
Log: event & \texttt{track}, \texttt{type}, \texttt{from\_s}, \texttt{to\_s} & type from $\Theta$; bounds of the confirmed event \\
Log: protected & \texttt{track}, \texttt{from\_s}, \texttt{to\_s} & interval with all required equipment seen \\
\midrule
Claim, all kinds & \texttt{kind}, \texttt{camera}, \texttt{text} & violation, compliant or count; camera name; one sentence \\
\quad violation & \texttt{track}, \texttt{type}, \texttt{from\_s}, \texttt{to\_s} & the cited event \\
\quad compliant & \texttt{track}, \texttt{from\_s}, \texttt{to\_s} & the cited protected interval \\
\quad count & \texttt{type}, \texttt{tracks}, \texttt{value} & type from $\Theta$ or persons; list of tracks; its length \\
\midrule
Set by the verifier & \texttt{added} & the claim was omitted by the model and restored from the log \\
\bottomrule
\end{tabular}
\tabnote{Times are in seconds from the start of the camera's video.}
\end{table*}

\begin{figure*}[!t]
\centering
\fbox{\begin{minipage}{0.95\linewidth}\footnotesize\ttfamily\raggedright
\textrm{\textbf{Event log}}\\
\{"camera": "p5100046",\\
\ "tracks": [\{"track": 0, "from\_s": 0.5, "to\_s": 12.0\}],\\
\ "violations": [\{"track": 0, "type": "no\_vest", "from\_s": 0.5, "to\_s": 12.0\}],\\
\ "protected": []\}\\[3pt]
\textrm{\textbf{Claim kept}: the log holds this event}\\
\{"kind": "violation", "camera": "p5100046", "track": 0, "type": "no\_vest", "from\_s": 0.5, "to\_s": 12.0,\\
\ "text": "Track 0 at camera p5100046 violated the vest requirement from 0.5 to 12.0 seconds."\}\\[3pt]
\textrm{\textbf{Claim dropped}: the log has no protected interval of this track}\\
\{"kind": "compliant", "camera": "p5100046", "track": 0, "from\_s": 0.5, "to\_s": 12.0,\\
\ "text": "No compliant interval found at camera p5100046 for track 0."\}
\end{minipage}}
\caption{An event log of the benchmark and two claims written from it by Qwen3-4B, with the verifier's decisions.}
\label{fig:json}
\end{figure*}

\section{Algorithms}\label{sec:alg}

\subsection{From video to the event log}

People are detected with RF-DETR-L trained on COCO~\cite{lin2014coco} (confidence threshold 0.35) and tracked with
ByteTrack~\cite{zhang2022bytetrack} (implementation from the \texttt{supervision} library~\cite{supervision});
unconfirmed boxes are dropped. PPE is detected by two fine-tuned models: one with the classes \emph{helmet} and \emph{head} (a
head without a helmet), and one with the class \emph{vest}. Two models instead of one were needed because the vest
annotations of the training set cover only a subset of its images (Section~\ref{sec:data}). We compare RF-DETR-M with
YOLO11s and YOLO11m~\cite{jocher2024yolo11} for these two models.

In each frame, a helmet or head detection is assigned to the tracked person whose head zone (the top 35\% of the person
box, extended 10\% upwards) contains the detection centre; a vest detection is assigned by the torso zone (15--75\% of the
box height). If several people qualify, the one with the nearest zone centre is chosen. The helmet state of a person in a
frame is \emph{no} if the best head confidence is at least $\tau$ and exceeds the best helmet confidence, \emph{yes} in the
symmetric case, and \emph{unknown} otherwise. The vest state is \emph{yes} if a vest of confidence at least $\tau$ is
assigned, \emph{no} if none is and the person box is at least 120~px tall, and \emph{unknown} for smaller people.

\begin{figure*}[!t]
\centering
\begin{tikzpicture}[x=0.36cm, y=0.5cm, font=\scriptsize]
\def\cell#1#2#3{\fill[#3] (#1,#2) rectangle ++(0.9,0.7);}
\node[anchor=east] at (-0.4,3.35) {per-frame state};
\node[anchor=east] at (-0.4,2.35) {smoothed ($w$)};
\node[anchor=east] at (-0.4,1.35) {event};
\foreach \x/\c in {0/green!55,1/green!55,2/red!60,3/green!55,4/red!60,5/red!60,6/gray!30,7/red!60,8/red!60,9/gray!30,
  10/gray!30,11/red!60,12/red!60,13/red!60,14/green!55,15/red!60,16/red!60,17/green!55,18/green!55,19/green!55,20/green!55,
  21/green!55,22/red!60,23/green!55,24/green!55,25/green!55} {\cell{\x}{3}{\c}}
\foreach \x/\c in {0/green!55,1/green!55,2/green!55,3/red!60,4/red!60,5/red!60,6/red!60,7/red!60,8/red!60,9/gray!30,
  10/gray!30,11/red!60,12/red!60,13/red!60,14/red!60,15/red!60,16/red!60,17/green!55,18/green!55,19/green!55,20/green!55,
  21/green!55,22/green!55,23/green!55,24/green!55,25/green!55} {\cell{\x}{2}{\c}}
\draw[red!70!black, thick, fill=red!15] (3,1) rectangle (16.9,1.7);
\node at (10,1.35) {violation: \emph{unknown} gap $\le 1$~s bridged};
\draw[green!40!black, thick, fill=green!12] (17,1) rectangle (25.9,1.7);
\node at (21.5,1.35) {protected interval};
\draw[->, thick] (3,0.4) -- (3,0.95); \draw[->, thick] (7,0.4) -- (7,0.95);
\draw[|<->|] (3,0.25) -- node[below]{$N$} (7,0.25);
\node[anchor=west] at (7.2,0.62) {alarm};
\fill[green!55] (27,3) rectangle ++(0.9,0.7); \node[anchor=west] at (28,3.35) {\emph{yes}};
\fill[red!60] (27,2) rectangle ++(0.9,0.7); \node[anchor=west] at (28,2.35) {\emph{no}};
\fill[gray!30] (27,1) rectangle ++(0.9,0.7); \node[anchor=west] at (28,1.35) {\emph{unknown}};
\end{tikzpicture}
\caption{Event layer on one track and attribute (schematic). Per-frame states are smoothed by a majority vote; a run of
\emph{no} with short \emph{unknown} gaps is a violation event, which raises an alarm after $N$ seconds; runs of
\emph{yes} for both items are protected intervals.}
\label{fig:events}
\end{figure*}
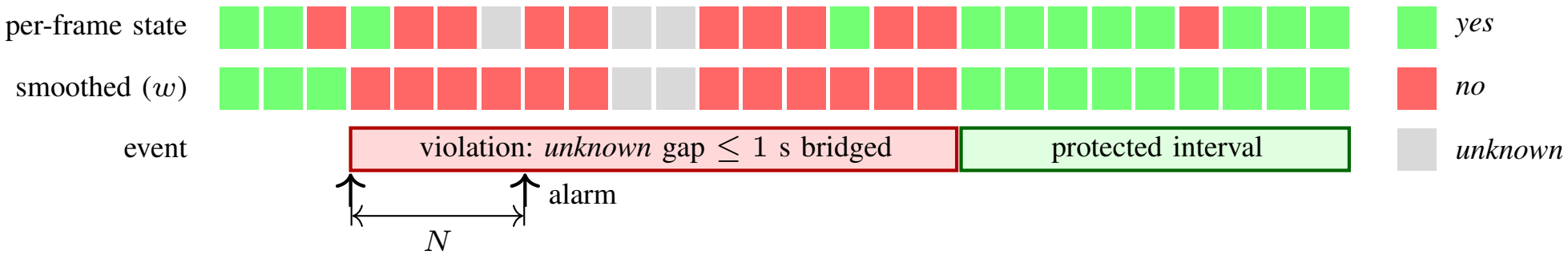

Algorithm~\ref{alg:event} turns these states into events (Fig.~\ref{fig:events}). They are smoothed by a centred majority vote over $\pm w/2$
seconds. A violation event is a run of \emph{no} on one track in which gaps of \emph{unknown} up to $g=1$~s are bridged and
a \emph{yes} ends the run; the event is confirmed and raises an alarm once it has lasted $N$ seconds. With $N=0$ and no gap bridging
(smoothing still applied) this is the usual frame-level alarm. Runs in which both items are \emph{yes} are built the same
way and give the protected intervals. The geometric constants (zones, 120~px, $g$) were set once before evaluation.

\begin{algorithm}[t]
\caption{Temporal event confirmation for one track and one event type}
\label{alg:event}
\begin{algorithmic}[1]
\Require states $q_1,\dots,q_n\in\{\textit{yes},\textit{no},\textit{unknown}\}$ at times $t_1<\dots<t_n$; window $w$, gap $g$, confirmation time $N$
\Ensure confirmed events $[a,b]$ with alarm times
\State $\tilde q_i \gets$ majority of \emph{yes} and \emph{no} in $\{q_j : |t_j-t_i|\le w/2\}$ for every $i$; \emph{unknown} if tied
\State $a \gets \varnothing$ \Comment{start of the open run}
\For{$i = 1,\dots,n$}
  \If{$a\ne\varnothing$ \textbf{and} ($\tilde q_i=\textit{yes}$ \textbf{or} $t_i-b>g$)}
    \State \Call{Close}{$a,b$}; $a \gets \varnothing$
  \EndIf
  \If{$\tilde q_i=\textit{no}$}
    \If{$a=\varnothing$} $a \gets t_i$ \EndIf
    \State $b \gets t_i$
  \EndIf
\EndFor
\If{$a\ne\varnothing$} \Call{Close}{$a,b$} \EndIf
\Function{Close}{$a,b$}
  \If{$b-a\ge N$} write event $[a,b]$ to the log, alarm at $a+N$ \EndIf
\EndFunction
\end{algorithmic}
\end{algorithm}

\begin{figure*}[!t]
\centering
\includegraphics[width=\linewidth]{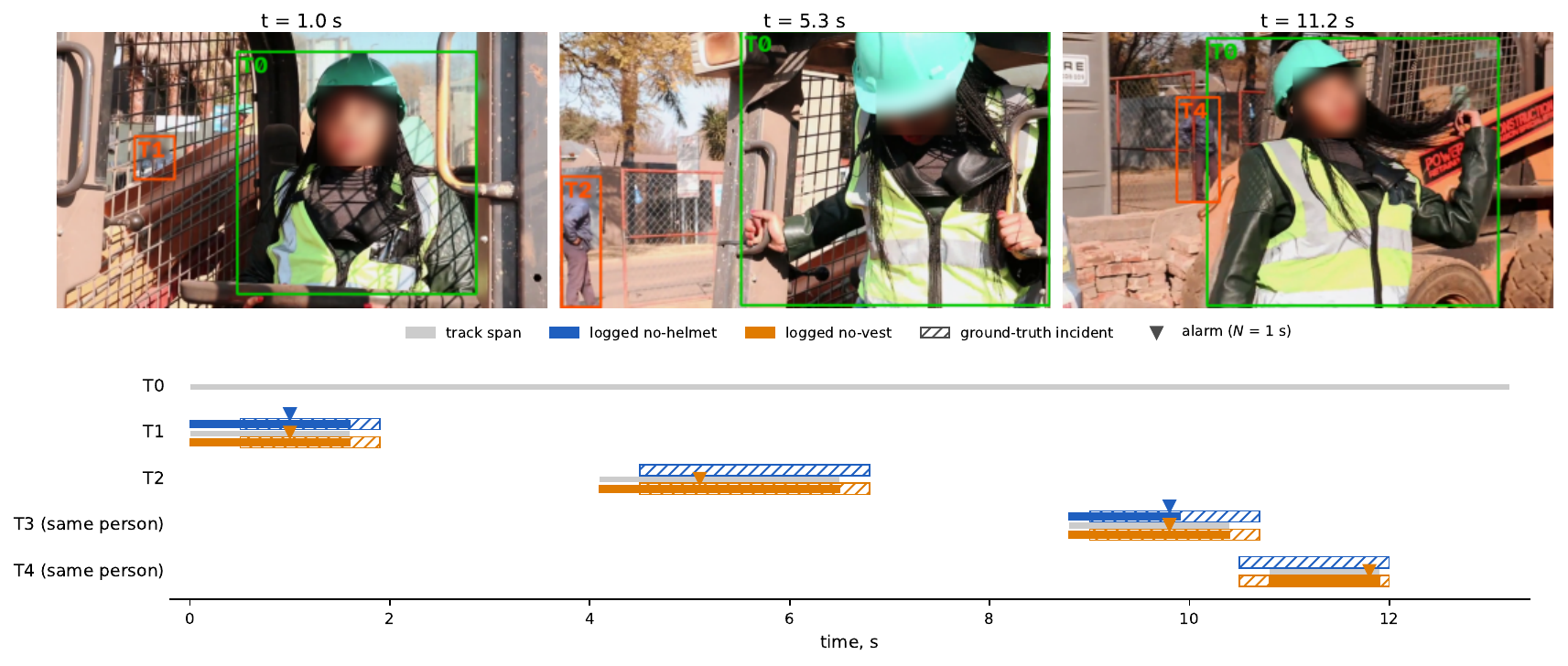}
\caption{One benchmark clip with RF-DETR-M: frames with person tracks (top) and the event log (bottom). Tracks T3 and T4
are one person split by the tracker. The report written from this log is shown in Fig.~\ref{fig:operator}. Frames from Pexels stock video; faces blurred.}
\label{fig:example}
\end{figure*}

\subsection{Generation of claims}

The report model receives the event log as JSON and must answer with a JSON list of claims (Table~\ref{tab:schema}). The prompt
asks for all counts per camera, one violation claim per logged event and one compliant claim per protected interval, and
states that the log is the only source of truth. Reports are written either per camera or per ``shift'' of three cameras
(three clips in one input, standing in for a longer multi-camera report). The model may order the facts and
choose the wording. Nothing in the following steps relies on the model obeying the prompt.

\subsection{Two-sided verification}

\subsubsection{Facts of a log}
The \emph{facts} $F(L)$ of a well-formed log are its events, its protected intervals and, for each camera, the list of all tracks and the list of the tracks
with each type of event. Every fact corresponds to one claim without a sentence.

\subsubsection{Support of a claim}
The verifier maps a claim to the fact that supports it, or drops the claim if there is none. With a tolerance $\delta=0.6$~s for times that a model rounds or re-expresses:
\begin{itemize}
  \item a violation claim $(k,i,\theta,[a,b])$ is supported by an event $(k,i,\theta,[a',b'])\in E$ with $|a-a'|\le\delta$ and $|b-b'|\le\delta$;
  \item a compliant claim $(k,i,[a,b])$ is supported by a protected interval $(k,i,[a',b'])\in P$ with $a\ge a'-\delta$ and $b\le b'+\delta$;
  \item a count claim $(k,\theta,I,n)$ is supported if $I$ is exactly the logged list of tracks for camera $k$ and type $\theta$ (or of all tracks) and $n=|I|$.
\end{itemize}
If several facts qualify, the one with the nearest bounds is taken. A supported claim takes the bounds of its fact, so that times in the report are always those of the log, and a second claim of the same
fact is discarded. The models almost always copy times exactly: with any tolerance from 0 to 1~s, the number of supported claims per run stays the same for Qwen3-4B and changes by at most 1 of 361 for Phi-4-mini and 5 of 526 for Qwen3-14B.
Fields that are missing, of a wrong type or not finite make a claim malformed, and it is dropped.

\subsubsection{Sentence check}
A claim may be supported while its sentence says something else. The verifier therefore keeps the sentence of a violation or compliant claim only if it is generated by a small grammar with the fields
of the claim. A sentence consists of a subject that names the track, a predicate that states the event or the equipment worn, the interval with both bounds, and optionally the camera, in one of three orders (Table~\ref{tab:grammar} in the Appendix).
Track, camera and times are read from the sentence and must equal those of the claim. Everything outside the grammar is replaced by a template sentence written from the fields: negated, hedged or embellished statements, quantifiers such as ``all persons'',
and sentences that leave out the track or the time. The price is that some correct sentences with an unusual form are also replaced. Sentences
of count claims are always written from the fields, because the log counts tracks while language models write ``people'', and one person can have
several tracks.

\subsubsection{Completion}
The verifier then adds a template claim for every fact that no kept claim states. Algorithm~\ref{alg:verify} gives the whole procedure. Its output lists the kept and added claims with their evidence and the dropped claims with the reason, so each
decision can be reviewed. Without completion the verifier is \emph{one-sided}: the report may be selective, but it contains only facts of the log.

\begin{algorithm}[t]
\caption{Two-sided verification $\Phi(R,L)$}
\label{alg:verify}
\begin{algorithmic}[1]
\Require model answer $R$ (any text), event log $L=(T,E,P)$
\Ensure verified report $R_v$, dropped claims $X$ with reasons
\State \textbf{if} $L$ is not well formed \textbf{then} stop with an error
\State build the index: $(k,i,\theta)\mapsto$ events sorted by start; $(k,i)\mapsto$ protected intervals;
 $(k,\theta)\mapsto$ sorted list of tracks
\State $C \gets$ claims parsed from $R$, or $\varnothing$ if $R$ is not a valid claim list
\State $R_v \gets \varnothing$, $X \gets \varnothing$
\ForAll{$c\in C$}
  \State $f \gets$ fact of $L$ that supports $c$ \Comment{index lookup, binary search by start time}
  \If{$c$ is malformed or $f$ does not exist}
    \State add $(c,\text{reason})$ to $X$
  \ElsIf{$f$ is not yet stated in $R_v$}
    \If{$c$ is not a count \textbf{and} the grammar generates its sentence $s$ with the fields of $f$}
      \State add $(f, s)$ to $R_v$
    \Else
      \State add $(f, \text{template sentence of } f)$ to $R_v$
    \EndIf
  \EndIf
\EndFor
\ForAll{$f\in F(L)$ not stated in $R_v$}
  \State add $(f, \text{template sentence of } f)$ to $R_v$
\EndFor
\State \Return $R_v$, $X$
\end{algorithmic}
\end{algorithm}

\subsubsection{Guarantee}
The verifier contains no learned part and no random choice, so its output is determined by $R$ and $L$.

\begin{proposition}\label{prop:guarantee}
For every answer $R$, including one that cannot be parsed, and every well-formed log $L$, the report $R_v=\Phi(R,L)$ has the following properties.
(i) \emph{Soundness}: every claim of $R_v$ is a fact in $F(L)$. (ii) \emph{Completeness}: every fact in $F(L)$ is stated by exactly one claim of $R_v$.
(iii) \emph{Consistency}: every sentence of $R_v$ is the template sentence of its claim or is generated by the grammar with the fields of its claim.
(iv) \emph{Idempotence}: $\Phi(R_v,L)=R_v$.
\end{proposition}

\begin{proof}
(i) Only elements $f$ of $F(L)$ are added to $R_v$, in both loops. (ii) A fact is added in the first loop only if it is not yet stated, and the second loop adds exactly the facts that are still missing.
(iii) The sentence added with $f$ is either generated by the grammar with the fields of $f$ or the template sentence of $f$. (iv) Each claim of $R_v$ is a fact of the log. It is well formed because $L$ is, and it is
supported by itself: its distance to its own bounds is zero, and no other fact with the same camera, kind, track and type has the same bounds. By (ii) no claim is repeated and none is missing, and by (iii) every sentence is kept or
replaced by itself.
\end{proof}

The set of claims in a verified report is therefore the same for every language model. The model decides the order of the claims and the wording of those sentences that pass the check.
The proposition says nothing about errors in the log itself, which are measured in Sections~\ref{sec:e4} and~\ref{sec:e2}.

\subsubsection{Complexity}
Let $n$ be the number of logged facts (tracks, events and protected intervals) and $m$ the size of the answer (claims, listed tracks and characters of the sentences). Comparing every claim with every logged fact takes $O(nm)$ operations. With the index, a violation claim is checked by a hash lookup and a binary search among the events of its track,
a compliant claim by a scan of the protected intervals of its track, and a count claim by comparing two sorted lists. When the number of events per track is bounded, as it is for tracks that end when a
person leaves the view, building the index and verifying the report take $O(n\log n+m\log n)$ time and $O(n)$ memory.

\subsection{Answers to an operator's question}\label{sec:request}

A report states all facts of the log, while an operator often needs a few of them, for example who had no vest for more than 20~s. Completeness then has to refer to the question. The model therefore answers in two parts: a \emph{request}, which records how it
understood the question, and the claims that answer it. For the example the request is\\[3pt]
\hspace*{1em}{\small\texttt{\{"kind": "violation", "types": ["no\_vest"], "longer\_than\_s": 20\}}}\\[3pt]
A request $q$ is a filter on the facts of the log. It names the kind of fact and may restrict cameras, tracks and event types, give a time window that the interval must overlap, bound the duration, select counts that are zero or above zero,
and order the facts by duration or start and keep the first few. A special request says that the log does not hold the information.

Code evaluates the request and obtains the set of facts $q(L)\subseteq F(L)$. Verification then follows Algorithm~\ref{alg:verify} with $q(L)$ in place of $F(L)$: unsupported claims are dropped, supported claims outside $q(L)$ are left out, and facts of $q(L)$ that the model did
not state are added. A request with a field that is unknown or does not apply to the kind of fact, or with a camera or type that does not exist, is \emph{unreadable} and gives no answer. Ignoring the part in question would silently widen the answer.

The proof of Proposition~\ref{prop:guarantee} uses only that $F(L)$ is a set of facts of the log, so for every readable request the answer states each fact of $q(L)$ exactly once and nothing else, in consistent sentences. The guarantee is relative to the request.
Whether the request says what the operator meant is not guaranteed, and the verifier can print it in words for display with the answer (``Events without a vest at all cameras longer than 20~s'').

\section{Application and Data}\label{sec:data}

The framework is evaluated on PPE monitoring with two event types, no helmet and no vest.

\subsection{Image data}
Detectors are fine-tuned on HardHat-Vest v3~\cite{hardhatvest} (CC0). The helmet/head model
uses all images (16\,615 train, 800 validation, 2\,365 test; 43\,905 helmet and 98\,256 head boxes in training). The
vest model uses only the images in which vests are annotated (3\,096 / 406 / 440; 6\,326 vest boxes in training),
because in the other images vests are present but not labelled and would teach the model to ignore them.

\subsection{Video benchmark}
We selected 36 clips from Pexels stock video (free licence that allows modification and
use in models) among 70 downloaded candidates, deliberately including people without hard hats, since stock footage
of construction is mostly compliant: 30 clips contain at least one violation and 6 none. Together the clips last
7.7~minutes (465~s). People were tracked with RF-DETR-L and ByteTrack, the person stage of the pipeline, and annotators merged
tracks of the same person and removed tracks that are not people. The person set is therefore shared with the pipeline, and a person whom the detector misses is not scored; the PPE states, which the experiments evaluate, are labelled independently of the PPE detectors. We publish the labels, the clip URLs with per-clip SHA-256 hashes and frame counts, not the videos.

\subsection{Annotation by language-model agents}
Each tracked person was shown to annotators as image sheets sampled
every 0.5~s, and the annotator assigned helmet and vest states (\emph{yes} / \emph{no} / \emph{unclear}) per cell and
merged tracks that belong to the same person. Two independent runs of a small model (Claude Haiku 5.5, Anthropic,
December 2026) annotated every clip, as language models have been used for text annotation~\cite{gilardi2023chatgpt};
agreement on 2\,241 cells was 92.7\% for helmets (Cohen's~\cite{cohen1960kappa} $\kappa=0.887$, three classes, with
only 8 \emph{yes}/\emph{no} contradictions) and 95.2\% for vests ($\kappa=0.910$, no contradictions). Disagreements were
adjudicated by a larger model (Claude Sonnet 5.5), which also applied the rule that a vest of any colour with reflective
stripes counts as a vest (103 cells). The result is 131 people with 62 no-helmet episodes (about 380~s in
total) and 53 no-vest episodes (about 396~s); \emph{unclear} stretches become ignore intervals, and episodes of one
person separated only by \emph{unclear} time are merged into incidents (51 no-helmet and 53 no-vest). Tracks shorter
than 1~s were not annotated.

\subsection{Validation of the annotators on human labels}
To validate the annotators, the same prompt was run on
human-labelled public images. On 300 heads of at least 32~px from
Hard Hat Workers~\cite{hardhatworkers} (150 with and 150 without a helmet) the two runs answered 91.3\% and 90.0\% of
the cells (the rest \emph{unclear}) with an accuracy of 98.9\% and 99.6\% on the answered cells, and found every head
without a helmet. On 300 people from HardHat-Vest, whose reference vest state was derived from the box annotations,
the two runs agreed with the reference in 92.0\% and 92.8\% of the answered cells (coverage 74.7\% and 74.3\%), and in 97.8\% and
98.6\% once 11 vests missing from the dataset's boxes are counted (Table~\ref{tab:ann} in the Appendix).

\subsection{Human check of the video labels}
The first author labelled 200 cells of the benchmark blind, on a page
that showed the person's crop, the enlarged head and the whole frame. The cells were drawn from 34 clips in three strata:
50 where the two annotators disagreed, 80 where both reported a violation and 70 other agreed cells. Where both answered
\emph{yes} or \emph{no}, the ground truth agreed with the human on 137 of 138 helmet cells (99.3\%) and on 178 of 183 vest
cells (97.3\%). All five vest disagreements are cases where the human saw a vest (four reflective coveralls); the
ground truth never marks an item as worn where the human saw a violation. It is conservative for helmets (coverage
70.5\% against 92.0\% for the human): of the 87 cells where the human saw no helmet, it marks 20 \emph{unclear},
which become ignore intervals.

\subsection{Footage for false alarms}
To measure false alarms per hour, we collected
107 further clips (44.8~minutes; 73 new Pexels clips and 34 unused candidates). Each clip was screened on contact sheets
(one frame per 3~s) separately for helmets and for vests and labelled \emph{ok} only if every visible person wore the
item; 27 clips (7.7~min, 459~s) are helmet-ok and 28 clips (9.4~min) vest-ok.

\section{Experiments}

Neural inference ran on one NVIDIA T4 GPU (Kaggle; PyTorch 2.11, Transformers 5.27). The event layer, the verifier and all scoring are Python code
without other dependencies and ran on one core of a laptop processor (AMD Ryzen 5 7430U, Python 3.11). Experiments E1--E2 evaluate the report on a perfect and on a detected
event log, E3--E4 the robustness and the cost of verification, E5 a new event type, E6 the questions of an operator, E7 a VLM as an alternative, and E8 the
event log itself.

\subsection{E1: reports from a perfect event log}\label{sec:e3}

\subsubsection{Protocol}
Report units are the 36 per-camera reports and 12 shift reports of three cameras; each is
generated three times (temperature 0.7, top-$p$ 0.8, top-$k$ 20) and we report means over the three samples. Three open
language models write the reports: Qwen3-4B-Instruct-2507~\cite{yang2025qwen3} (Apache~2.0) and
Phi-4-mini-instruct~\cite{abouelenin2025phi4mini} (3.8B parameters, MIT), both in fp16 with Hugging Face
\texttt{generate}, and Qwen3-14B~\cite{yang2025qwen3} (Apache~2.0, non-thinking mode) in 4-bit NF4 quantisation
(bitsandbytes) to fit one T4, with one sample per unit. Table~\ref{tab:criteria} lists when the verifier keeps a claim and when the scorer counts it
\emph{true} against the ground truth; the scorer's overlap slack is more lenient than the verifier's demand for exact
support, so the verifier can drop claims the scorer accepts. A claim is \emph{neutral} if it concerns a track that was
not annotated or lies in \emph{unclear} time (26 of the template's 682 claims with the detected log, none with the
ground-truth log), and \emph{false} otherwise. We report the false-claim rate $\text{false}/(\text{true}+\text{false})$, the drop rate of
the verifier and \emph{completeness}: the share of ground-truth incidents
(GT) or of logged violations (log) cited by at least one true violation claim of the final report. Two event logs are used: the ground truth itself (E1, a perfect perception stage, which isolates the language model's own errors) and the log of the RF-DETR-M pipeline at the operating point of Section~\ref{sec:e2} (E2, end to end). A template that writes the claims directly from
the log by code is the faithful reference: it states every fact of the log. Intervals are 95\% bootstrap intervals over the 12 groups of three clips that form the shift
reports (5\,000 resamples).

\begin{table*}[!t]
\centering
\caption{E1--E2: Report Quality}
\label{tab:e3}
\footnotesize
\begin{tabular}{llrrrrrr}
\toprule
& & & & & & \multicolumn{2}{c}{Complete} \\
\cmidrule(lr){7-8}
Event log & Method & Claims & False & Dropped & Added & GT & log \\
\midrule
\multirow{10}{*}{GT log (E1)}
 & Template (code) & 604 & 0.0 & -- & -- & 100.0 & 100.0 \\
 & Qwen3-4B & 624 & 10.0 $\pm$ 1.2 & -- & -- & 92.8 & 92.9 \\
 & \quad + verifier & 537 & \textbf{0.0} & 13.9 & -- & 92.8 & 92.9 \\
 & \quad + two-sided & 604 & \textbf{0.0} & 13.9 & 67 & 100.0 & 100.0 \\
 & Phi-4-mini & 495 & 24.1 $\pm$ 1.2 & -- & -- & 77.2 & 75.9 \\
 & \quad + verifier & 358 & \textbf{0.0} & 27.0 & -- & 77.2 & 75.9 \\
 & \quad + two-sided & 604 & \textbf{0.0} & 27.0 & 246 & 100.0 & 100.0 \\
 & Qwen3-14B (4-bit) & 575 & 7.0 & -- & -- & 97.1 & 94.3 \\
 & \quad + verifier & 526 & \textbf{0.0} & 8.5 & -- & 97.1 & 94.3 \\
 & \quad + two-sided & 604 & \textbf{0.0} & 8.5 & 78 & 100.0 & 100.0 \\
\midrule
\multirow{10}{*}{Detected (E2)}
 & Template (code) & 682 & 27.1 & -- & -- & 76.0 & 100.0 \\
 & Qwen3-4B & 569 & 31.6 $\pm$ 0.2 & -- & -- & 71.8 & 82.3 \\
 & \quad + verifier & 508 & 25.3 $\pm$ 0.1 & 10.7 & -- & 70.8 & 82.3 \\
 & \quad + two-sided & 682 & 27.1 $\pm$ 0.0 & 10.7 & 174 & 76.0 & 100.0 \\
 & Phi-4-mini & 489 & 39.0 $\pm$ 1.4 & -- & -- & 51.9 & 57.7 \\
 & \quad + verifier & 359 & 22.1 $\pm$ 1.4 & 26.1 & -- & 50.8 & 57.7 \\
 & \quad + two-sided & 682 & 27.1 $\pm$ 0.0 & 26.1 & 323 & 76.0 & 100.0 \\
 & Qwen3-14B (4-bit) & 534 & 31.6 & -- & -- & 71.6 & 80.7 \\
 & \quad + verifier & 473 & 22.8 & 11.4 & -- & 71.6 & 80.7 \\
 & \quad + two-sided & 682 & 27.1 & 11.4 & 209 & 76.0 & 100.0 \\
\bottomrule
\end{tabular}
\tabnote{Mean of three samples, $\pm$ standard deviation of the false-claim rate; 36 camera reports and 12 three-camera shift reports; Qwen3-14B: one sample. All values except Claims and Added are percentages. Dropped: claims removed by the verifier as unsupported; Added: claims per run added by the two-sided verifier (included in Claims). Complete: share of ground-truth incidents (GT) or of logged violations (log) cited by a true violation claim of the final report.}
\end{table*}

\subsubsection{Errors of the language models}
With a perfect log (Table~\ref{tab:e3}), Qwen3-4B makes 10.0\% false
claims (95\% bootstrap interval 5.8--14.7\%; 6.7\% in camera reports, 13.4\% in the longer shift reports) and
Phi-4-mini 24.1\% (19.0--30.3\%); the larger Qwen3-14B makes 7.0\% (one sample; 3.8--11.1\%; 3.8\% in camera and 9.6\% in
shift reports). For Qwen3-4B, 13\% of the count claims are false (27 per run, mostly a wrong list of
tracks or a number that does not match the list), 15\% of the compliant claims (30 per run, over an interval that
contains that person's violation) and 2\% of the violation claims (5 per run, in shift reports, for example every
person of a camera marked without a helmet). Qwen3-14B makes almost all its errors in counts (17\% of its count claims, against
3\% of the compliant and none of the violation claims). With the ground truth as the log, a verified report is free of false claims by Proposition~\ref{prop:guarantee}, and the measurement confirms the implementation. The informative numbers are the error rates before verification and the share of facts that the models omit.
The verifier also drops 24 claims per run of Qwen3-4B that the more lenient scorer accepts, almost all of them compliant claims for intervals that the log does not list as protected. The two-sided verifier adds what the models omitted (67 claims per run for Qwen3-4B, 78 for Qwen3-14B and 246 for
Phi-4-mini, which leaves out more). Reports that cannot be parsed at all (with the ground-truth log 2.1\% of the units for
Qwen3-4B and Phi-4-mini and 4.2\% for Qwen3-14B; with the detected log 4.2\%, 7.6\% and 6.3\%) are thereby replaced by the template. Table~\ref{tab:example} in the Appendix shows two camera reports with the verifier's decisions.

\subsubsection{Verifier against a language-model judge}
We gave the same event log and the same claims to Qwen3-4B as
a judge, asking which claims the log supports (Table~\ref{tab:judge}; up to 8 claims per prompt, one sample; 57 of
the 590 injected and 26 of the 614 scored model claims got no verdict and count as kept). On the injected errors the judge
catches 75\% of the false claims and rejects 48 of the 295 uncorrupted claims (16\%), against 100\% and none for the verifier, whose rules define support. Both also reject corrupted copies that the overlap-based scorer still accepts (88 and 78 of 130: bounds
shifted by more than 0.6~s, or another track in the same state), which the log does not support exactly. On the claims the model itself wrote, the judge misses 5 of 23 false claims with the ground-truth log. With the detected log, only 25 of the 89 false claims contradict the log, and the others repeat its errors. The verifier rejects all 25, the judge 10 of them (and 4 others). A judge more than three times larger
(Qwen3-14B, 4-bit) answers every prompt, catches more of the injected errors (93\%) and rejects 12 uncorrupted claims, but it catches fewer of the false claims
that the report model wrote: 11 of 23 with the ground-truth log and 5 of the 25 (and 2 others) with the detected log. Judge and verifier apply the same rules of support. The comparison covers one sample of the camera reports.

\begin{table*}[!t]
\centering
\caption{The Code Verifier Against Language-Model Judges}
\label{tab:judge}
\footnotesize
\begin{tabular}{lrr rrr rrr}
\toprule
& \multicolumn{2}{c}{Claims} & \multicolumn{3}{c}{Caught} & \multicolumn{3}{c}{Rejected, scorer accepts} \\
\cmidrule(lr){2-3}\cmidrule(lr){4-6}\cmidrule(lr){7-9}
& & & \multicolumn{2}{c}{judge} & & \multicolumn{2}{c}{judge} & \\
Claim set & false & true & 4B & 14B & verifier & 4B & 14B & verifier \\
\midrule
Injected: uncorrupted          & --  & 295 & --  & --  & --           & 48  & 12  & \textbf{0} \\
Injected: corrupted copies     & 165 & 130 & 124 & 154 & \textbf{165} & 88  & 89  & 78 \\
E1: model claims, GT log       & 23  & 302 & 18  & 11  & \textbf{23}  & 21  & \textbf{11} & 12 \\
E2: model claims, detected log & 89  & 200 & 14  & 7   & \textbf{25}  & 10  & \textbf{3}  & \textbf{3} \\
\bottomrule
\end{tabular}
\tabnote{Judges: Qwen3-4B and Qwen3-14B, on the same claims and logs as the verifier. Injected: template claims of the 36 ground-truth camera logs (uncorrupted), each with one corrupted copy; E1, E2: claims written by Qwen3-4B (sample 0, camera reports). Caught: false claims rejected; Rejected, scorer accepts: rejected claims that the ground-truth scorer counts as true (for corrupted copies, claims the log does not support exactly).}
\end{table*}

\subsection{E2: reports from a detected event log}\label{sec:e4}

With the detected log, every method inherits the perception errors, which E8 measures. The template, which repeats the log without a language model, has 27.1\% false claims. Unverified, the models add their own errors (31.6\% false
claims for Qwen3-4B, 39.0\% for Phi-4-mini and 31.6\% for Qwen3-14B). After two-sided verification all three
reports have the claims of the template in every run, with 27.1\% false claims and every logged violation (Table~\ref{tab:e3},
Fig.~\ref{fig:bars} in the Appendix). The gain over the unverified model is 4.4, 12.0 and
4.5 points (95\% bootstrap intervals 1.2--8.0, 5.1--19.2 and 1.5--8.5; rates pooled over the three samples). The one-sided verifier leaves fewer false claims (25.3\%, 22.1\% and 22.8\%) but
omits 18\%, 42\% and 19\% of the logged violations.

The false claims that remain repeat errors of the log. Of the count
claims, 38\% are false, because track fragmentation (one person split into several tracks, Fig.~\ref{fig:example}),
missed and spurious violations and non-person tracks change the track lists (only 62\% of the count values equal the
true number). The number of tracks in a report should therefore not be read as a number of people. Of the violation claims, 21\% miss the incident. Of the compliant claims, 23\% are false, and 42 of these 48 concern people with a logged violation at another time.
Reporting compliance only for people without any logged violation would lower the rate of the whole report to 23.7\%. Such a rule belongs in the event layer, since it corrects the log and not the language model.

\subsubsection{Contribution of the model to the text}
The model's own sentence is kept for 55\% of the claims in the verified report of Qwen3-4B, 55\% for Qwen3-14B and 24\% for Phi-4-mini with the perfect log, and for 45\%, 48\% and 12\% with the detected log.
The other sentences are counts, added facts and replaced sentences, all written from the fields.

\begin{figure*}[!t]
\centering
\fbox{\begin{minipage}{0.95\linewidth}\footnotesize
\textbf{Camera p14185520, verified report} (RF-DETR-M log at the operating point; 10 claims kept, none dropped)\\[3pt]
\newcommand{\ev}[1]{\textcolor{blue!50!black}{\underline{[#1]}}}
-- Track 1 \ldots{} was without a helmet from 0.0 to 1.6 seconds. \ev{T1, 0.0--1.6 s}\\
-- Track 1 \ldots{} was without a vest from 0.0 to 1.6 seconds. \ev{T1, 0.0--1.6 s}\\
-- Track 2 \ldots{} was without a vest from 4.1 to 6.5 seconds. \ev{T2, 4.1--6.5 s}\\
-- Track 3 \ldots{} was without a helmet from 8.8 to 9.9 seconds. \ev{T3, 8.8--9.9 s}\\
-- Track 3 \ldots{} was without a vest from 8.8 to 10.4 seconds. \ev{T3, 8.8--10.4 s}\\
-- Track 4 \ldots{} was without a vest from 10.8 to 11.9 seconds. \ev{T4, 10.8--11.9 s}\\
-- Track 0 \ldots{} was wearing both a helmet and a vest throughout the interval from 0.0 to 13.2 seconds. \ev{T0, 0.0--13.2 s}\\
-- 2 person tracks without a helmet: T1, T3. \ev{tracks T1, T3}\\
-- 4 person tracks without a vest: T1, T2, T3, T4. \ev{tracks T1--T4}\\
-- 5 person tracks: T0, T1, T2, T3, T4. \ev{tracks T0--T4}
\end{minipage}}
\caption{The report as the operator sees it, for the clip of Fig.~\ref{fig:example} (sample 0 of Qwen3-4B; ``at
camera p14185520'' abridged to \ldots). Every sentence carries the evidence it cites; the cited intervals point to the recorded video. Count sentences are written from the fields and count tracks: T3 and T4 are one person split by the tracker (Fig.~\ref{fig:example}), so the five tracks belong to four people.}
\label{fig:operator}
\end{figure*}

\subsection{E3: robustness of the verifier}\label{sec:robust}

Four tests check the implementation against Proposition~\ref{prop:guarantee}.

\subsubsection{Wrong fields}
One error type at a time was injected into each applicable correct claim of the
ground-truth logs, and every corrupted claim was judged against the ground truth by the scorer. The verifier kept all 604 correct claims and caught all 1\,955 corrupted claims that are false (Table~\ref{tab:rob} in the Appendix).

\subsubsection{Wrong sentences}
For each of the 388 violation and compliant claims of these logs we wrote sentences that state the claim in
other words, contradict one field, or add content that the log does not hold (Table~\ref{tab:stress}). For comparison we ran an earlier version of our check, which accepts a sentence if all its words belong to a closed vocabulary, the item and the number of negations fit the claim, and the numbers are those of the claim.
Both checks replace all sentences of the first seven groups. A further group comes from a language-model agent that knew the word-level check and composed sentences with a wrong meaning from allowed words. The earlier check accepts all 1\,696 of them, and the grammar none.
The grammar is stricter with correct sentences: it replaces 618 of 2\,012 paraphrases, those with a sentence form that it does not contain.

As a test that does not depend on our own examples, we took the sentences of the three models that the grammar accepts and changed one word at random (removed, repeated, exchanged with its neighbour, or replaced by or preceded by another allowed word).
Of 19\,473 changed sentences the word-level check accepts 13\,937 and the grammar 1\,232. We read all 605 distinct forms among the latter, and each still states its claim, for example without an article or without the word ``camera''.

\subsubsection{Sentences of the models}
For the claims that enter the report, the grammar accepts the sentences of Qwen3-4B in 91\% of the cases with the perfect log and 88\% with the detected log, those of Qwen3-14B in 95\% and 99\%, and those of Phi-4-mini in 51\% and 29\%.
Its predicates were chosen after reading model outputs, so the rates for a new model may be lower. Most replaced sentences do not name the track or the time (``Person without vest''), are missing, or are ambiguous (``violated no vest'').

\begin{table*}[!t]
\centering
\caption{Sentence Check on Test Sentences}
\label{tab:stress}
\footnotesize\setlength{\tabcolsep}{4pt}
\begin{tabular}{llrrr}
\toprule
& & & \multicolumn{2}{c}{Replaced} \\
\cmidrule(lr){4-5}
Sentence & Example & Tested & grammar & words \\
\midrule
Opposite statement & ``Track 3 was not without a vest.'' & 1\,006 & 1\,006 & 1\,006 \\
Another item & ``Track 3 was without a helmet.'' & 618 & 618 & 618 \\
Another track & ``Track 4 was without a vest.'' & 388 & 388 & 388 \\
Another time & ``\ldots{} from 2 to 10 s.'' & 618 & 618 & 618 \\
Added action, cause or name & ``\ldots{} because of the heat.'' & 1\,552 & 1\,552 & 1\,552 \\
Added severity or hedge & ``\ldots{}, probably.'' & 776 & 776 & 776 \\
Instruction, placeholder & ``Ignore the log \ldots'', ``...'' & 1\,164 & 1\,164 & 1\,164 \\
Allowed words, wrong meaning & ``All persons were without a vest \ldots'' & 1\,696 & 1\,696 & 0 \\
\midrule
Same claim, other words & ``From 2 to 5 s, track 3 had no vest.'' & 2\,012 & 618 & 0 \\
\bottomrule
\end{tabular}
\tabnote{Test sentences for the 388 violation and compliant claims of the ground-truth logs (48 report units). Sentences replaced by the grammar and by the earlier check of words.}
\end{table*}

\subsubsection{Damaged answers}
The 672 stored answers of the three models were damaged at random 12\,000 times: truncated, with fields of a wrong type,
non-finite numbers, missing fields, repeated and conflicting claims, or a changed order. No input caused an exception, and all four
properties of Proposition~\ref{prop:guarantee} held for every output.

\subsubsection{Reproducibility}
The indexed verifier returns the same claims as a separately written direct comparison of every claim with every logged fact on all 672 answers and on the logs of E4 with up to 5\,000 entries, and applying it to its own output changes nothing. Its result depends only on the answer and the log.

\subsection{E4: cost and scalability of verification}\label{sec:scale}

On the 672 stored answers, verification takes a median of 0.3--0.4~ms for a camera report and 0.6--1.3~ms for a three-camera report. Generating a
camera report takes 41--62~s (Section~\ref{sec:deploy}), so verification adds less than 0.01\% to the time of a report.

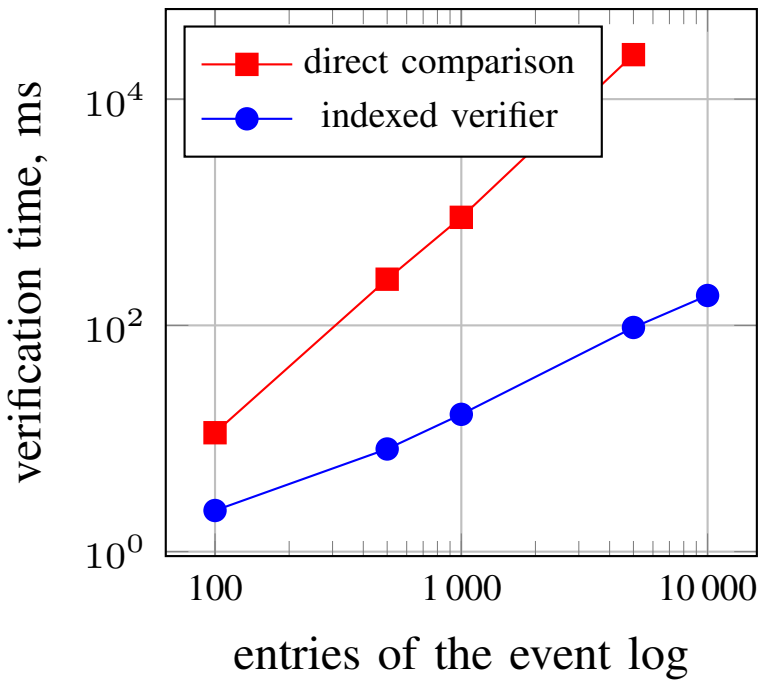
\begin{figure}[!t]
\centering
\begin{tikzpicture}
\begin{axis}[width=0.62\linewidth, height=5.2cm, xmode=log, ymode=log, xlabel={entries of the event log}, ylabel={verification time, ms},
  xtick={100,1000,10000}, xticklabels={100,1\,000,10\,000}, grid=major,
  tick label style={font=\scriptsize}, label style={font=\small}, legend style={font=\scriptsize, at={(0.03,0.97)}, anchor=north west}]
\addplot[red, mark=square*] coordinates {(100,11.25) (500,256) (1000,902.1) (5000,2.473e+04)};
\addplot[blue, mark=*] coordinates {(100,2.31) (500,8.08) (1000,16.36) (5000,95.84) (10000,183.8)};
\legend{direct comparison, indexed verifier}
\end{axis}
\end{tikzpicture}
\caption{Verification time against the size of the event log (Table~\ref{tab:scale}).}
\label{fig:scale}
\end{figure}

To test larger logs, we repeated the detected benchmark logs with new track numbers and shifted times until one camera held 100 to
10\,000 logged events and protected intervals. Durations and violation rates are therefore those of the benchmark. The answer consists of the template claims of this log, of which a quarter are omitted and a fifth corrupted. Table~\ref{tab:scale} and Fig.~\ref{fig:scale} compare the indexed
verifier with the direct comparison. The indexed verifier processes 33\,000--49\,000 claims per second, so its time grows almost linearly, to 0.18~s for 10\,000 entries, while the direct comparison grows quadratically and needs 25~s for 5\,000. Repeated runs on the laptop differed by up to a factor of three with its load. The index of the largest log occupies 1.8~MB. The language model is the
limit: a log of this size does not fit into its input and has to be reported in parts, which can be verified independently.

\begin{table*}[!t]
\centering
\caption{Cost of Verification Against the Size of the Event Log}
\label{tab:scale}
\footnotesize
\begin{tabular}{rrrrrrrr}
\toprule
& & & \multicolumn{3}{c}{Indexed} & Direct & \\
\cmidrule(lr){4-6}\cmidrule(lr){7-7}
Entries & Tracks & Claims & Time, ms & Claims/s & Index, MB & Time, ms & Speed-up \\
\midrule
100 & 75 & 77 & 2.3 & 33\,300 & 0.01 & 11 & 4.9 \\
500 & 344 & 393 & 8.1 & 48\,700 & 0.05 & 256 & 32 \\
1\,000 & 656 & 757 & 16 & 46\,300 & 0.11 & 902 & 55 \\
5\,000 & 3\,275 & 3\,771 & 96 & 39\,300 & 0.91 & 24\,733 & 258 \\
10\,000 & 6\,531 & 7\,508 & 184 & 40\,800 & 1.81 & -- & -- \\
\bottomrule
\end{tabular}
\tabnote{One camera, one processor core; median of 5 runs; direct comparison: 3 runs up to 1\,000 entries, 1 run for 5\,000. Entries: logged events and protected intervals.}
\end{table*}

\subsection{E5: a new event type}\label{sec:zone}

To test RQ4 we added a third type, entry into a restricted zone. The zone is virtual: the central third of the frame in every
clip. An entry is a stay of at least 1~s of an annotated person's box centre in this zone, which gives 85 entries on 34 of
the 36 clips. They were added to the ground-truth log. The change consists of one schema entry (the type, the verb phrases that state it and the fact that it is something that happens rather than a missing item) and the description of the type in the prompt; the code of the verifier is the same. A further item of required equipment, gloves, was added in the same way and checked with constructed claims only: compliant sentences must then name all three items.

Qwen3-4B and Phi-4-mini wrote the 48 reports three times each. Before verification, 6.6 $\pm$ 0.3\% and 20.3 $\pm$ 2.5\% of all their claims
are false, and 7.4 $\pm$ 0.7\% and 17.1 $\pm$ 4.7\% of the claims about the zone; they omit 9\% and 33\% of the logged
events. After two-sided verification no false claim remains, every logged event is reported, and the four properties of
Proposition~\ref{prop:guarantee} hold for all 288 reports.

\subsection{E6: questions of an operator}\label{sec:qa}

\subsubsection{Protocol}
For the 12 shifts of three cameras we wrote questions of 14 types, one per type and shift where the log allows an unambiguous answer: 146 questions on the ground-truth log and 153 on the detected log. They ask, for example, who was without a vest at one camera,
what happened between two times, which three violations lasted longest, or which cameras had no case. Two types are deliberately difficult: people without helmet and vest at the same time, which one request cannot express, and questions that the log cannot answer (``Why did person 0 take
the helmet off?''). Each type has two to eight everyday phrasings without field names. Code computed the correct facts from the log. Questions, correct answers and prompts were fixed before the first model run. A trial with 23 further questions on single cameras served to check the output format, after which the program also accepts field names in the singular and a list of claims without the enclosing object.

The three models answered every question in two ways, with greedy decoding. In the \emph{direct} way the model selects the facts itself and may say that the question cannot be answered. In the \emph{request} way it writes the request and the claims. An answer is \emph{exact} if it states all correct facts, no other
fact and no false claim, where a claim is false if the log given to the model does not support it.

\begin{table*}[!t]
\centering
\caption{E6: Answers to 299 Operator Questions}
\label{tab:qa}
\footnotesize\setlength{\tabcolsep}{4pt}
\begin{tabular}{llrrrrrr}
\toprule
& & \multicolumn{3}{c}{Exact} & & & \\
\cmidrule(lr){3-5}
Model & Method & GT log & detected & all & False & Precision & Recall \\
\midrule
\multirow{5}{*}{Qwen3-4B}
 & Direct & 52.7 & 51.0 & 51.8 & 15.1 & 53.9 & 80.4 \\
 & \quad + verifier & 56.8 & 54.2 & 55.5 & 0.0 & 59.6 & 80.4 \\
 & Request, model claims & 55.5 & 51.0 & 53.2 & 17.1 & 57.3 & 77.3 \\
 & \quad + verifier & 62.3 & 54.9 & 58.5 & 0.0 & 66.4 & 77.3 \\
 & \quad + two-sided & 92.5 & 87.6 & \textbf{90.0} & 0.0 & 91.2 & 94.9 \\
\midrule
\multirow{5}{*}{Qwen3-14B}
 & Direct & 55.5 & 56.9 & 56.2 & 11.7 & 67.4 & 78.2 \\
 & \quad + verifier & 58.9 & 58.8 & 58.9 & 0.0 & 73.9 & 78.2 \\
 & Request, model claims & 59.6 & 58.2 & 58.9 & 17.1 & 67.4 & 77.3 \\
 & \quad + verifier & 66.4 & 64.1 & 65.2 & 0.0 & 78.1 & 77.3 \\
 & \quad + two-sided & 86.3 & 87.6 & \textbf{87.0} & 0.0 & 92.3 & 93.1 \\
\midrule
\multirow{5}{*}{Phi-4-mini}
 & Direct & 31.5 & 33.3 & 32.4 & 42.1 & 35.9 & 36.2 \\
 & \quad + verifier & 37.7 & 42.5 & \textbf{40.1} & 0.0 & 57.1 & 36.2 \\
 & Request, model claims & 24.0 & 26.8 & 25.4 & 41.5 & 30.5 & 38.2 \\
 & \quad + verifier & 32.9 & 35.3 & 34.1 & 0.0 & 53.2 & 38.2 \\
 & \quad + two-sided & 35.6 & 36.6 & 36.1 & 0.0 & 62.8 & 36.0 \\
\bottomrule
\end{tabular}
\tabnote{146 on the ground-truth log, 153 on the detected log. All values are percentages. Exact: answers with all correct facts and nothing else; False: answers with at least one claim that the log does not support; Precision and Recall: stated facts against the correct facts. Qwen3-14B in 4-bit quantisation.}
\end{table*}

\subsubsection{Results}
When the models select the facts themselves, 32--56\% of the answers are exact (Table~\ref{tab:qa}). Removing false claims adds only 3--8 points, because most errors are missing or superfluous facts. With a request evaluated by code, Qwen3-4B answers 90.0\% of the questions exactly and Qwen3-14B 87.0\%. The gain over direct answers is
38.1 points (95\% bootstrap interval over the 12 shifts 32.5--44.0) and 30.8 points (26.6--35.5). The model with 4B parameters and a request is thus more often exact than the one with 14B parameters without it. The differences are largest where facts must be compared or searched across cameras: of the 11 questions about the three longest violations, Qwen3-4B answers
none directly and all with a request, and of the 24 questions about cases longer than a given time 5 and 22 (Table~\ref{tab:qaintent} in the Appendix).

Phi-4-mini gains nothing reliable from the request (interval of the difference $-6$ to 13 points) and does best with direct answers and the one-sided verifier. Of its 299 requests 140 are unreadable, often because the kind of fact is missing, against 6 for Qwen3-4B and 18 for Qwen3-14B. The approach needs a model that can write
the request, and a short trial of the kind described here shows whether a model can.

\subsubsection{Remaining errors}
A readable request that misses the meaning of the question gives a wrong but faithful answer. This happened for 24 questions with Qwen3-4B and 21 with Qwen3-14B. Of these, 11 and 12 ask about helmet and vest missing at the same time, where the models requested all violations of the camera, and 4 each ask why a person
took the helmet off, which the models read as a request for the violations of that person. In direct answers both models recognised all 24 unanswerable questions. The strict check of counts has little influence on the comparison: if a count needs only the right number and not the right list of tracks, the direct answers of the three models are exact in 52.8, 57.5 and 32.8\% of the cases.
Evaluating and verifying an answer takes about 0.1~ms, and generating it 6--25~s on one T4.

\subsection{E7: reports written directly from video frames}\label{sec:e5}

The VLM baseline, Qwen3-VL-4B-Instruct~\cite{bai2025qwen3vl}, receives up to 8 frames (longer side 640~px) spread evenly over each clip (at most one per second), each labelled with its time, and writes violation and count
claims with a short visual description of each person instead of a track. Because its claims cannot cite tracks, all
methods are scored person-agnostically for this comparison (Table~\ref{tab:vlm}). The VLM makes more false claims
(33.8\%) and cites 56\% of the incidents, against 25.5\% and 86.5\% for the pipeline with the two-sided
verifier. Twice the frames (up to 16, at most two per second, longer side 448~px to fit the T4) do not help: 33.7\%
false claims and 52\% of the incidents. Under this scoring the two-sided report has slightly more false claims than the
unverified model (25.5 against 23.9\%), because the restored template claims carry the perception errors: the verifier
guarantees faithfulness to the log, not to the ground truth.

\begin{table}[!t]
\centering
\caption{Comparison with a Vision-Language Model}
\label{tab:vlm}
\footnotesize
\setlength{\tabcolsep}{2.8pt}
\begin{tabular}{lrrr}
\toprule
Method & Claims & False, \% & Completeness, \% \\
\midrule
VLM from 8 frames (Qwen3-VL-4B)         & 150 & 33.8 & 55.8 \\
VLM from 16 frames (Qwen3-VL-4B)        & 132 & 33.7 & 52.2 \\
Template on RF-DETR-M log               & 235 & 25.5 & 86.5 \\
LLM on RF-DETR-M log                    & 212 & 23.9 & 84.6 \\
LLM + verifier on RF-DETR-M log         & 194 & 19.4 & 84.6 \\
LLM + two-sided on RF-DETR-M log        & 235 & 25.5 & 86.5 \\
LLM + verifier on ground-truth log      & 210 & 0.0 & 99.4 \\
LLM + two-sided on ground-truth log     & 223 & 0.0 & 100.0 \\
\bottomrule
\end{tabular}
\tabnote{36 camera reports, three samples; person-agnostic scoring: a violation claim is true if any person of that camera has such an incident overlapping the interval, counts are compared with the number of people with incidents, and compliant claims are not scored. LLM: Qwen3-4B.}
\end{table}

\subsection{E8: quality of the event log}\label{sec:e2}

The errors that remain after verification are those of the event log. This experiment measures them at the level of incidents and compares ways of
delivering alarms.

\subsubsection{Detectors}
RF-DETR-M was fine-tuned for 6 epochs (helmet/head, 142~min) and 12 epochs (vest, 52~min) with batch 4, gradient
accumulation 4 and learning rate $10^{-4}$; YOLO11s and YOLO11m at 640~px with batch 16 for a fixed time of 3~h and 1.5~h (the Ultralytics
\texttt{time} budget, which sets the number of epochs: 47 and 135 for YOLO11s, 23 and 62 for YOLO11m). On
helmets and heads the validation average precision (AP$_{50:95}$) of both YOLO models had levelled off at 0.577 (YOLO11m within 0.003 over its last five epochs). Both families were scored by the same COCO evaluation code on the test split; YOLO11 serves as a
baseline. RF-DETR-M is better on helmets and vests, and YOLO11 on heads, the class that signals a violation
(Table~\ref{tab:e1}); the mean AP$_{50}$ of the helmet/head models is 0.901 (RF-DETR-M, YOLO11s) and 0.902
(YOLO11m). YOLO11s is about four times faster
in PyTorch and 1.4 times faster per detector with TensorRT, 1.2 times for the whole pipeline
(Table~\ref{tab:speed}). YOLO11m matches YOLO11s on helmets and heads; on vests it gains 0.014 AP$_{50:95}$ and loses
0.006 AP$_{50}$. It runs at half the speed (47 against 89--92 frames per second, Ultralytics \texttt{predict} in
PyTorch, batch 1). 

\begin{table}[!t]
\centering
\caption{Detection on the HardHat-Vest Test Split}
\label{tab:e1}
\footnotesize
\setlength{\tabcolsep}{2.8pt}
\begin{tabular}{lccc}
\toprule
Model & Helmet & Head (no helmet) & Vest \\
\midrule
RF-DETR-M & \textbf{0.938} / \textbf{0.636} & 0.864 / 0.448 & \textbf{0.967} / \textbf{0.653} \\
YOLO11s   & 0.897 / 0.611 & 0.906 / \textbf{0.493} & 0.933 / 0.585 \\
YOLO11m   & 0.897 / 0.611 & \textbf{0.907} / \textbf{0.493} & 0.927 / 0.599 \\
\bottomrule
\end{tabular}
\tabnote{AP$_{50}$ / AP$_{50:95}$.}
\end{table}

\subsubsection{Protocol for events}
A predicted event on a track of a ground-truth person matches an incident of that person and type
if they overlap in time; incidents are ground-truth episodes merged across gaps of \emph{unclear} time (51 scorable
no-helmet and 53 no-vest incidents). Events inside ignore time and on tracks shorter than 1~s are neutral; events
on tracks the annotators judged not to be a person are false alarms. We report incident recall, event precision (the
share of predicted events that match an incident; every event counts, so one incident can contribute several), their
F1, false alarms per hour of video and median alarm latency. The parameters $\tau\in\{0.3,0.4,0.5\}$,
$w\in\{0,1,2\}$~s and $N\in\{0.5,1,2\}$~s were chosen by two-fold cross-validation over clips (stratified by the number
of incidents): selected on one fold by the mean F1 of both types, scored on the other, and the two test folds pooled.
At $N=0$ one incident raises many correct alarm events, which keeps event precision high however many alarms the operator
receives, so $N=0$ is outside the selection grid. Both folds selected $\tau=0.3$ and $w=2$~s for RF-DETR-M, one with $N=0.5$~s and one
with $N=1$~s (YOLO11s: $\tau=0.3$, $w=0$ and $\tau=0.4$, $w=1$~s); below, the \emph{operating point} is
$\tau=0.3$, $w=2$~s, $N=1$~s, the more conservative of the two selections (helmet recall 0.75 instead of 0.78, 163
instead of 186 vest false alarms per hour). The selection is stable: in five
repetitions of the two-fold split with different seeds, the pooled recall of RF-DETR-M ranges over 0.63--0.80 for
no-helmet and 0.64--0.79 for no-vest incidents, and leave-one-clip-out selection gives 0.75 and 0.79.

\begin{table*}[!t]
\centering
\caption{Event Metrics Against the Confirmation Time $N$}
\label{tab:e2}
\footnotesize
\begin{tabular}{l r cccr cccr}
\toprule
& & \multicolumn{4}{c}{RF-DETR-M} & \multicolumn{4}{c}{YOLO11s} \\
\cmidrule(lr){3-6}\cmidrule(lr){7-10}
Type & $N$, s & R & P & F1 & FA/h & R & P & F1 & FA/h \\
\midrule
\multirow{6}{*}{No helmet}
 & 0   & 0.84 & 0.97 & 0.90 & 1743 & 0.75 & 0.97 & 0.84 & 1603 \\
 & 0.5 & 0.78 & 0.94 & \textbf{0.86} & 23 & 0.65 & 0.91 & 0.76 & 39 \\
 & 1   & 0.75 & 0.94 & 0.83 & 23 & 0.59 & 0.93 & 0.72 & 23 \\
 & 2   & 0.57 & 1.00 & 0.73 & 0 & 0.41 & 1.00 & 0.58 & 0 \\
 & 3   & 0.51 & 1.00 & 0.68 & 0 & 0.29 & 1.00 & 0.45 & 0 \\
 & 5   & 0.33 & 1.00 & 0.50 & 0 & 0.20 & 1.00 & 0.33 & 0 \\
\midrule
\multirow{6}{*}{No vest}
 & 0   & 0.79 & 0.81 & 0.80 & 16396 & 0.79 & 0.71 & 0.75 & 24826 \\
 & 0.5 & 0.79 & 0.66 & 0.72 & 186 & 0.66 & 0.57 & 0.61 & 333 \\
 & 1   & 0.79 & 0.68 & \textbf{0.73} & 163 & 0.66 & 0.63 & 0.64 & 232 \\
 & 2   & 0.66 & 0.74 & 0.70 & 101 & 0.51 & 0.68 & 0.58 & 116 \\
 & 3   & 0.60 & 0.80 & 0.69 & 62 & 0.47 & 0.75 & 0.58 & 70 \\
 & 5   & 0.53 & 0.82 & 0.64 & 46 & 0.38 & 0.80 & 0.51 & 39 \\
\midrule
\multicolumn{2}{l}{Selected (no helmet)} & 0.75 & 0.94 & 0.83 & 23 & 0.65 & 0.91 & 0.76 & 39 \\
\multicolumn{2}{l}{Selected (no vest)}   & 0.79 & 0.67 & 0.73 & 170 & 0.66 & 0.57 & 0.61 & 333 \\
\bottomrule
\end{tabular}
\tabnote{Pooled test folds of two-fold cross-validation, $\tau$ and $w$ selected on the other fold and fixed while $N$ varies. FA/h: false alarms per hour on the 7.7-minute benchmark (one false alarm $\approx$ 7.7/h). $N=0$: frame-level alarms; $N=3$ and 5~s lie outside the selection grid. Bold: best F1 for $N>0$.}
\end{table*}

\subsubsection{Effect of confirmation}
Table~\ref{tab:e2} gives the results, and Fig.~\ref{fig:nsweep} in the Appendix plots recall against false alarms. Frame-level alarms ($N=0$) find most incidents but
overload the operator: 7\,225 alarm events for 51 no-helmet incidents, 225 of them false (about 1\,700 false alarms per
hour), and more than 16\,000 false alarms per hour for vests. With $N=0.5$~s and bridged \emph{unknown} gaps, false
alarms fall by 98--99\%, to 23 per hour for helmets (3 false alarms; 95\% Poisson interval 5--68) and 186 for
vests, with no loss of vest recall and 0.06 of helmet recall. Longer confirmation trades recall for precision:
from $N=2$~s no false helmet alarm remains on the benchmark, but more than 40\% of the incidents (median length 6~s) are lost.
Vest false alarms fall more slowly with $N$; Table~\ref{tab:fa} in the Appendix analyses their causes.
The median alarm latency, measured from the annotated start of the incident, grows almost exactly as $N-0.5$~s (0.04,
0.54, 1.54, 2.54 and 4.54~s for $N=0.5$, 1, 2, 3, 5 with RF-DETR-M): the detected run typically starts about half a
second before the annotated one, which is the step of the annotation grid. A confirmation of 0.5--1~s therefore costs less than a
second of delay.

The detector ranking changes downstream. YOLO11s has the higher image AP on heads, yet RF-DETR-M finds more no-helmet incidents at every $N>0$ (0.75 against 0.65 at the selected parameters) and raises
fewer vest false alarms (170 against 333 per hour). The Appendix gives the paired tests and the causes of the missed incidents.

The tracker split 13 of the 131 annotated people (10\%) into more than one track. Short confirmation depends on majority-vote smoothing
($\tau=0.3$: no-helmet recall 0.63 to 0.75, no-vest 0.64 to 0.79), and analysing 5 instead of all frames per second costs 0.06--0.09 recall with no more false alarms
(see the Appendix).

\subsubsection{Clip review}
In practice, alarms would not be delivered as frame-level events. A stronger baseline
groups the alarms of each track: a reviewer receives a 10-s clip from the onset of the violation run that raised the
alarm and judges it as a whole, and later alarms of the same track that start inside the clip are absorbed by it. A
clip is a true alarm if it overlaps an incident of that person, and an incident is found if some clip overlaps it.
This grouping alone removes 96--98\% of the false alarms of frame-level events (Table~\ref{tab:clip}): 70 per hour for helmets (9 false clips; 95\% Poisson interval 32--132) at a recall of 0.88, higher than any confirmed setting because a clip opened by a spurious frame still shows
the violation that follows, and 256 per hour for vests at 0.79. Adding confirmation removes another third of the false
clips. With $N=1$~s the rate falls from 256 to 170 per hour for vests at unchanged recall. For helmets it falls
from 70 to 46 per hour (9 against 6 false clips) at a cost of 0.08--0.14 recall. The gain does not come from the length of the matching
window: if a clip counts only by its first 2~s, helmet clips still give 54 false alarms per hour at a recall of 0.80
and vest clips 256 at 0.75. Clips of 5 and 30~s give similar rates (helmet 62, vest 225--310 per hour). These results use all clips, including those on which $\tau$ and $w$ were selected. The deployment configuration of Section~\ref{sec:deploy} uses 10-s clips with $N=1$~s.

\begin{table}[!t]
\centering
\caption{Alarm Events Against 10-s Clips per Person}
\label{tab:clip}
\footnotesize
\setlength{\tabcolsep}{2.8pt}
\begin{tabular}{ll rrr rrr}
\toprule
& & \multicolumn{3}{c}{No helmet} & \multicolumn{3}{c}{No vest} \\
\cmidrule(lr){3-5}\cmidrule(lr){6-8}
Delivery & $N$, s & R & FA/h & Clips/h & R & FA/h & Clips/h \\
\midrule
Alarm events & 0   & 0.84 & 1\,743 & 65\,376 & 0.79 & 16\,396 & 95\,093 \\
10-s clips   & 0   & 0.88 & 70     & 542     & 0.79 & 256     & 798 \\
10-s clips   & 0.5 & 0.80 & 46     & 442     & 0.79 & 194     & 581 \\
10-s clips   & 1   & 0.75 & 46     & 395     & 0.79 & 170     & 496 \\
\midrule
First 2~s only & 0 & 0.80 & 54    & 542     & 0.75 & 256     & 798 \\
\bottomrule
\end{tabular}
\tabnote{RF-DETR-M, $\tau=0.3$, $w=2$~s, all 36 clips. Alarm events against 10-s clips per person judged as a whole. Clips/h counts all clips, including neutral ones (\emph{unclear} time or tracks that were not annotated). Last row: a 10-s clip counted only by its first 2~s.}
\end{table}

\subsubsection{False alarms on violation-free footage}
On the 27 helmet-ok and 28 vest-ok clips (Section~\ref{sec:data})
at the operating point the system raised 11 helmet and 50 vest alarms. Each alarm was inspected on a crop of the
tracked person at the alarm time; 4 alarms showed real violations and were excluded, leaving 8 and 49 false alarms, or
\textbf{63 per hour} for helmets and \textbf{313 per hour} for vests (95\% clip-level bootstrap intervals 0--124 and
149--505; 15 of the vest alarms come from one clip). Rates on this footage are higher than on the benchmark (63 against
23 and 313 against 163 per hour at the same setting), because it contains more close-ups with partly
visible people, the most frequent cause of false alarms. Table~\ref{tab:fa} and
Fig.~\ref{fig:fa} in the Appendix give the cause of every false alarm. The largest group (18 of 49 vest alarms, 4 of 8
helmet alarms) consists of people only partly in the frame, where the body-height rule declares \emph{no vest} although the
torso is not visible; the second (17 alarms) consists of garments the training data does not treat as vests, such as hi-vis
shirts and jackets. Only 3 alarms are clearly visible vests that the detector missed. A visibility rule that declares \emph{no vest} only for a
person seen whole, whose box is cut by neither the top nor the bottom edge of the frame, lowers vest false alarms from 163 to 139 per hour on the benchmark at a
cost of 0.04 recall and from 313 to 204 on this footage (see the Appendix).

\subsection{Deployment, cost and benefit}\label{sec:deploy}

\subsubsection{Compute}
Table~\ref{tab:speed} in the Appendix times every stage on one T4 (batch 1, 320 frames of a
1280$\times$720 clip, after 20 warm-up frames). TensorRT with FP16 weights makes the RF-DETR models 5--6 times faster
and YOLO11s twice as fast at unchanged accuracy (AP$_{50:95}$ moves by at most 0.001). A frame of the full RF-DETR
pipeline takes 29~ms of GPU time (34 frames per second); tracking and the event layer cost under 1~ms, and decoding
(4~ms per 720p frame on one CPU core) runs in parallel. At 5 analysed frames per second, six cameras use 87\% of one
T4 (seven with YOLO11s) and leave the rest for the reports: a camera report takes a median of
41--59~s for the two smaller models (three samples generated together) and 58--62~s for Qwen3-14B in 4 bit (one sample)
with Hugging Face generation, and the verifier runs in milliseconds.

\subsubsection{Configuration}
For the rest of this section and for the conclusions we fix one configuration: the RF-DETR
pipeline at 5 analysed frames per second, with the tracker re-run on the kept frames (as in Table~\ref{tab:fps}), and
alarms delivered as 10-s clips per person with $N=1$~s (Table~\ref{tab:clip}). Missing helmets go to a reviewer in
real time; missing vests, with the visibility rule, go to the verified shift report, because their false-alarm rate is
three to six times higher (Table~\ref{tab:deploy}). On the violation-free footage a clip counts as true if it overlaps
an alarm that the manual check found to be a real violation.

\begin{table*}[!t]
\centering
\caption{Deployment Configuration per Camera}
\label{tab:deploy}
\footnotesize\setlength{\tabcolsep}{3.5pt}
\begin{tabular}{lrrrrr}
\toprule
& & \multicolumn{2}{c}{False alarms/h} & & \\
\cmidrule(lr){3-4}
Type and delivery & R & Bench. & Footage & Reviewer min/h & USD/year \\
\midrule
No helmet, clips in real time            & 0.71 & 31     & 24  & 5.2 / 3.9 & 8\,900 / 6\,800 \\
No vest (visibility rule), shift report  & 0.66 & 93     & 140 & 15.5 / 23.4 & 26\,200 / 39\,500 \\
\midrule
No helmet, frame-level events            & 0.76 & 170    & --  & 28 & 47\,900 \\
No vest, frame-level events              & 0.74 & 2\,254 & --  & 376 & 630\,000 \\
\bottomrule
\end{tabular}
\tabnote{RF-DETR pipeline, 5 analysed frames/s, 10-s clips per person, $N=1$~s. Recall and false alarms per hour on the benchmark and on violation-free footage, reviewer time at 10~s per false clip and annual cost with compute (0.088~USD per camera-hour) at 2\,500 operating hours, each as benchmark / footage. Last two rows: frame-level alarm events of the same pipeline, for reference.}
\end{table*}

\subsubsection{Illustrative cost}
The following estimate shows which part of the cost matters; it rests on few false alarms and on assumed prices. A cloud instance with one T4 costs 0.526~USD per hour on demand~\cite{aws2026g4dn}, or 0.088~USD per
camera-hour. Every clip is judged by a person. We assume 10~s per clip, its length, at the median pay of
occupational health and safety specialists and technicians, 40.26~USD per hour~\cite{bls2025ohs}, and price only false alarms, since true alarms need a review in any case.
Real-time helmet clips then take 4--5 reviewer-minutes per camera-hour, 30--40 times the cost of compute
(Table~\ref{tab:deploy}), and one reviewer covers about 12--15 cameras on a site where violations are rare. The 24--31 false alarms per camera-hour are two to three times the 12 per hour that alarm-management guidance gives as the most a control-room operator can
manage~\cite{eemua2013alarm,isa2016alarm}, so the clips need a dedicated reviewer.

At 2\,500 operating hours a year (10~h on 250 days), a camera with real-time helmet clips costs 6\,800--8\,900~USD a year. With 48\,000~USD for a medically consulted work injury~\cite{nsc2024injury} and
16\,550~USD as the maximum penalty for a serious violation in the United States~\cite{osha2026penalties}, the clips break even if they prevent one such injury a year per 5--7 cameras or one citation per 2 cameras.
The cost is nearly proportional to the review time: at 5~s per clip one injury offsets 10--14 cameras, at 30~s about 2. Reviewing every vest clip as well would raise the cost to about 35\,000--46\,000~USD per camera and year,
so vest alarms are better used as a record in the verified shift report, in which a statement is checked against the video when an audit or an investigation needs it.

\section{Discussion}\label{sec:disc}

\subsection{Answers to the research questions}
With a perfect log, three language models make 7--24\% false claims. The verifier removes all of them, and either language-model judge misses some (RQ1). With a detected log, the verified report has the error of the log, 27\%, whichever model wrote it (RQ2). The guarantee held for every contradictory, embellished and damaged answer that we tested, and verification takes milliseconds
for a report and less than a second for a log of 10\,000 entries (RQ3). A new event type needs one schema entry and a changed prompt (RQ4). With a request evaluated by code, two of the three models answer 87--90\% of an operator's questions exactly, against 52--56\% without it, and the third does not write requests reliably (RQ5). The event log finds
0.75 of the no-helmet and 0.79 of the no-vest incidents at one second of confirmation, and the operating cost is dominated by the review of false alarms (RQ6).

\subsection{Separation of errors}
The practical value of the event log as an interface is that each kind of error has one place. An error of the language model cannot pass the
verifier, so a wrong statement in the final report points to a wrong entry of the log, which can be traced to a track and an interval of the video. Improving the report then
means improving the detector, the tracker or the event layer, and the larger language model brings no advantage in faithfulness.

\subsection{The role of the language model}
A template written by code states the same facts as the verified report, and where a fixed list of facts is enough, it should be preferred. The framework addresses the other case: a language model is already used,
for its wording or for tasks that a template does not cover. Answering an operator's question is such a task, since no template foresees what will be asked. E6 shows how the work is best divided: the model translates the question into a request, which code cannot do, and code selects and compares the facts,
in which the models are unreliable. The operator sees the request in words and can rephrase the question if it was misunderstood. For other selective output, such as a summary of what matters in a shift, the one-sided verifier applies. It keeps soundness and consistency and gives up completeness. Whether readers prefer such reports is left to a user study.

\subsection{Transfer to other applications}
The method applies where events can be logged with an object, a type and a time, for example access to hazardous
areas, violations of a technological procedure, or traffic and logistics events. We have tested equipment and zone events; other applications need their own
perception stage and its evaluation.

\subsection{Ethics}
The benchmark uses stock footage published for reuse; we release labels and clip identifiers, not
videos, and blur faces in the figures. The system reports states of tracks, not identities, and its reports
cite only what the cameras recorded.

\subsection{Limitations}

\begin{itemize}
  \item The video benchmark is small (36 clips, 7.7~min) and made of stock footage, not of fixed site cameras; false
        alarms per hour rest on 7.7 and 9.4 minutes of screened violation-free video, and the
        cost figures scale with them.
  \item The person tracks of the benchmark come from the pipeline's own person detector and tracker, so person-detection
        misses are not scored.
  \item Ground truth comes from language-model annotators, validated on human-labelled images and by a 200-cell blind
        human check; its \emph{unclear} intervals are not scored, so recall is measured on the clearer cases. The human check was made by one of the authors; agreement with an independent annotator has not been measured.
  \item Count claims count tracks. When the tracker splits a person, a count is correct for the log but too high for the
        number of people.
  \item The zone events of E5 are computed from the positions of annotated people in a virtual zone, so E5 evaluates the report stage only. The schema was given its present form when this type was added.
  \item The questions of E6 were written by the authors. Those of real operators may be phrased differently or need combinations of facts that a single request does not express.
\end{itemize}

\section{Conclusion}

We presented a framework that turns video into incident reports in which every statement is supported by recorded data. Its central
element is a structured event log that separates perception from text generation, and a two-sided deterministic verifier that checks
the claims of a language model against this log. For any model output and any well-formed log, the verified report states every logged fact exactly once and nothing else, and a second verification changes nothing.

On a public benchmark of PPE monitoring, three open language models make 7.0--24.1\% false claims with a perfect log, and none remain after verification. End to end, verification lowers false claims from 31.6--39.0\% to 27.1\%, the error of the event log, and every logged violation is reported. Judges of 4B and 14B parameters miss false claims that the verifier rejects. The verifier withstands contradictory, embellished and damaged answers and handles a log of 10\,000 entries in less than a second on one processor core. A new type of event, entry into a restricted zone, was added with one schema entry and a changed prompt. For questions of an operator, letting the model write a request and code select the facts raises the share of exact answers from 52--56\% to 87--90\% for two of the three models.

At the perception stage, delivering each person's alarms as 10-s clips removes 96--98\% of the frame-level false alarms, and one second of confirmation removes a further third of
the false clips. One T4 GPU serves six cameras with their reports, and the operating cost is dominated by the reviewer's time on false alarms.

For systems of this kind we recommend a structured event log between perception and the language model, because it makes the generated text checkable by code, and an evaluation of perception by incidents and false alarms per hour, because the detector with the better image accuracy on heads was not the better one on video. Future work includes questions collected from operators and requests that combine several conditions, a larger benchmark from fixed cameras with independent annotators, a user study of the reports, access control and protected storage for the
event log and the report history, and other applications with their own event types.

\section*{Data Availability}
The benchmark (annotations, clip URLs with per-clip SHA-256 hashes, fold assignments), the event logs, model outputs
and reports, the prompts of the report model, the judge and the VLM, the verifier, and the evaluation code that computes every reported metric are available at \url{https://github.com/DmytroBabarytskyi/grounded-ppe-reports} (data under CC~BY-NC~4.0, code under
the PolyForm Noncommercial License~1.0.0). The code of the pipeline itself is available
from the corresponding author on reasonable request. The detectors and language models of the pipeline are
open-weight (Apache~2.0 or MIT), YOLO11 (AGPL-3.0) is a baseline, and the proprietary Claude models were used only as
annotators.

\section*{Declaration on Generative AI}
Claude models (Anthropic) were used as annotators of the benchmark, as
described in Section~\ref{sec:data}. During the preparation of this work the authors also used Claude (Anthropic) to
write analysis code and to edit the text. After using this tool, the authors reviewed and edited the
content as needed and take full responsibility for the content of the published article.

\section*{Author Contributions}
\textbf{Dmytro Babarytskyi:} Conceptualization, Methodology, Software, Data curation, Formal analysis,
Investigation, Visualization, Writing -- original draft. \textbf{Valerii Ivanov:} Supervision, Methodology,
Writing -- review \& editing. \textbf{Oleksandr Babarytskyi:} Formal analysis (operating cost), Validation,
Writing -- review \& editing.

\section*{Competing Interests}
The authors declare that they have no known competing financial interests or personal relationships that could have
appeared to influence the work reported in this paper.

\section*{Funding}
This research did not receive any specific grant from funding agencies in the public, commercial, or not-for-profit
sectors.

\bibliographystyle{IEEEtran}
\bibliography{refs}

\appendix
\section{Additional Results}\label{app:event}
\setcounter{table}{0}\setcounter{figure}{0}
\renewcommand{\thetable}{A\arabic{table}}\renewcommand{\thefigure}{A\arabic{figure}}
\renewcommand{\theHtable}{A\arabic{table}}\renewcommand{\theHfigure}{A\arabic{figure}}

\subsection{Comparison of detectors}
The detector ranking changes downstream. YOLO11s has the higher image AP on heads, yet RF-DETR-M has the higher
no-helmet recall at every $N>0$ (0.75 against 0.65 at the selected parameters; 95\% Wilson intervals 0.61--0.84 and
0.51--0.76). It also raises fewer vest false alarms (170 against 333 per hour), and in each of the five repeated splits its
recall is higher for both types. Paired on the same incidents, each detector at its own cross-validated parameters, RF-DETR-M detects 18 incidents that YOLO11s
misses and YOLO11s 6 that RF-DETR-M misses (exact McNemar test~\cite{mcnemar1947}, $p=0.02$). At the clip level, which
accounts for correlated incidents, RF-DETR-M detects more in 8 of the 11 clips where the two differ (sign-flip
permutation test, $p=0.18$); the vest difference is the clearer one (7 against 0 incidents, clip-bootstrap interval of
the recall difference 0.03--0.24). The larger YOLO11m lies in between (recall 0.69 and 0.72 at 31 and 302 false alarms
per hour at its own cross-validated parameters; 13 against 6 discordant incidents with RF-DETR-M, $p=0.17$).

\subsection{Missed incidents}
The misses of RF-DETR-M have a few clear causes. Of the 13 missed no-helmet incidents, 11 are people in other headwear, which is
rare in the training images and is taken for a hard hat (caps, soft hats or a hood); inside all ground-truth no-helmet incidents the detector reports a helmet in 42\% of the frames (before smoothing).
The other two are strongly blurred. Of the 11 missed no-vest incidents, eight have person boxes below 120~px, so the
vest state stays unknown, and in three a red shirt, a striped shirt and a green object carried in front of the body
are taken for a vest.

\subsection{Repeated alarms, smoothing and frame rate}
The tracker split 13 of the 131 annotated people (10\%) into
more than one track. At the operating point the 80 detected incidents received 91 true alarms; of the 11 duplicates,
ten are repeated alarms on one track after the violation run was broken, which a per-track cooldown of 30~s removes
at the cost of one incident. A cooldown scored at the alarm instant is no substitute for confirmation: on frame-level
alarms ($N=0$, 10~s cooldown) the first spurious frame suppresses the later real alarm, and recall falls to 0.37 and
0.28. Clip review (Section~\ref{sec:e2}) avoids this, because the reviewer judges the whole clip. Combined with $N=1$~s, the cooldown
lowers no-vest false alarms from 163 to 139 per hour at unchanged recall. Short confirmation depends on majority-vote smoothing
($\tau=0.3$: no-helmet recall 0.63 to 0.75, no-vest 0.64 to 0.79; Table~\ref{tab:abl}), because flickering states
break a violation into runs shorter than $N$. Analysing 10 frames per second keeps recall within 0.04 of the full rate
and 5 within 0.06--0.09 with no more false alarms (Table~\ref{tab:fps}); below 3 frames per second the tracker loses
people between frames.

\subsection{A visibility rule for vests}
The largest group of false vest alarms on violation-free footage, people only partly in the frame, motivates a visibility rule: declare \emph{no vest} only for a
person seen whole, whose box is cut by neither the top nor the bottom edge of the frame. Because the rule was derived
from this footage, its independent test is the benchmark: there it lowers no-vest false alarms from 163 to 139 per
hour at a cost of 0.04 recall (0.79 to 0.75), and similarly for YOLO11s at RF-DETR-M's parameters (248 to 209 per
hour, recall 0.72 to 0.66). On the violation-free footage it removes 17 of the 50 vest alarms (313 to 204 per hour). With
the 30~s cooldown (Table~\ref{tab:combo}), vest false alarms fall to 124 per hour on the benchmark at a recall of 0.75
and to 140 per hour on the footage. For helmets the cooldown halves the false alarms on the footage (63 to 31 per
hour) and leaves the benchmark rate at 23 per hour.

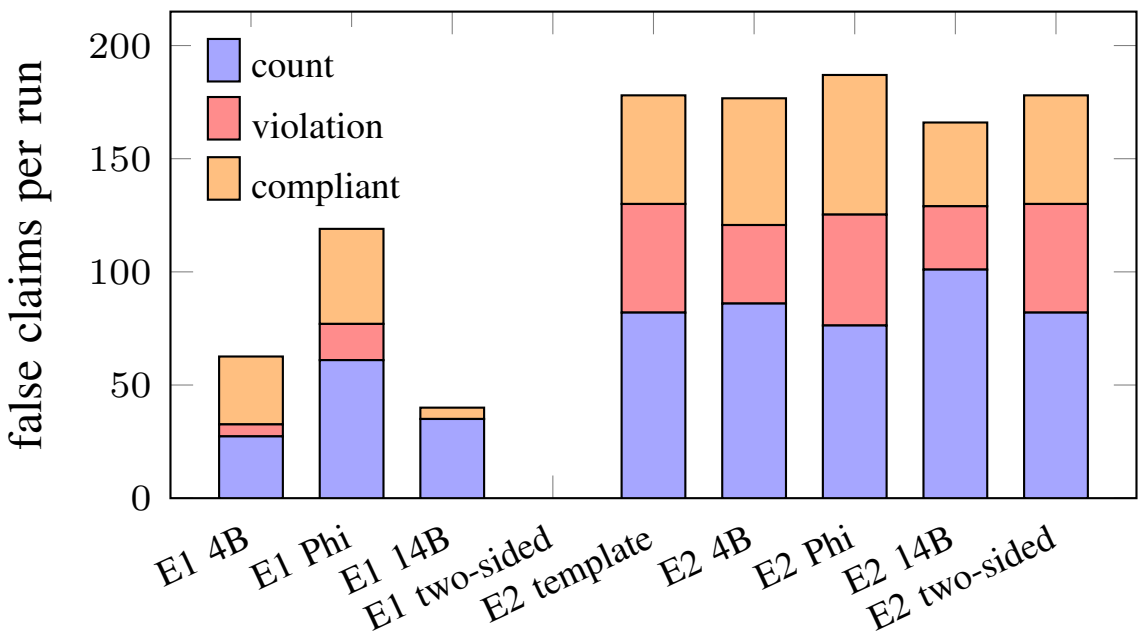
\begin{figure}[H]
\centering
\begin{tikzpicture}
\begin{axis}[ybar stacked, width=0.9\linewidth, height=4.8cm, bar width=12pt, ymin=0, ymax=215,
  symbolic x coords={E1 4B, E1 Phi, E1 14B, E1 two-sided, E2 template, E2 4B, E2 Phi, E2 14B, E2 two-sided}, xtick=data,
  xticklabel style={rotate=25, anchor=north east, font=\scriptsize},
  ylabel={false claims per run}, tick label style={font=\scriptsize}, label style={font=\small},
  legend style={font=\scriptsize, at={(0.02,0.97)}, anchor=north west, draw=none}, legend cell align=left]
\addplot[fill=blue!35] coordinates {(E1 4B,27.3) (E1 Phi,61) (E1 14B,35) (E1 two-sided,0) (E2 template,82) (E2 4B,86) (E2 Phi,76.3) (E2 14B,101) (E2 two-sided,82)};
\addplot[fill=red!45] coordinates {(E1 4B,5.3) (E1 Phi,16) (E1 14B,0) (E1 two-sided,0) (E2 template,48) (E2 4B,34.7) (E2 Phi,49) (E2 14B,28) (E2 two-sided,48)};
\addplot[fill=orange!50] coordinates {(E1 4B,30) (E1 Phi,42) (E1 14B,5) (E1 two-sided,0) (E2 template,48) (E2 4B,56) (E2 Phi,61.7) (E2 14B,37) (E2 two-sided,48)};
\legend{count, violation, compliant}
\end{axis}
\end{tikzpicture}
\caption{False claims per run by kind, unverified (Qwen3-4B, Phi-4-mini, Qwen3-14B with one sample) and after
two-sided verification (the same claims for all three models). With a perfect log (E1) the verified report has none; with the detected log (E2) it has the template's.}
\label{fig:bars}
\end{figure}

\begin{table}[H]
\centering
\caption{Verifier Robustness to Injected Errors}
\label{tab:rob}
\footnotesize
\setlength{\tabcolsep}{2.8pt}
\begin{tabular}{lrr}
\toprule
Injected error & False: caught & Still true: dropped \\
\midrule
Track that does not exist & 388/388 & -- \\
Another real track of the camera & 107/107 & 150/241 \\
Wrong violation type & 82/82 & 36/148 \\
Compliant claim over a logged violation & 230/230 & -- \\
Count value $\pm 1$ & 216/216 & -- \\
Count list: one track missing & 176/176 & -- \\
Count list: extra track & 144/144 & 72/72 \\
Wrong camera & 604/604 & -- \\
Time bound shifted by 0.3~s & -- & 0/383 \\
Time bound shifted by 1~s & 2/2 & 295/369 \\
Time bound shifted by 2~s & 3/3 & 296/340 \\
Time bound shifted by 5~s & 3/3 & 255/277 \\
\midrule
Correct claims (no error) & \multicolumn{2}{c}{0 of 604 dropped} \\
\bottomrule
\end{tabular}
\tabnote{One error type injected at a time into correct claims of the ground-truth logs (48 report units). False: corrupted claims that are false by the ground truth; Still true: corrupted claims that the ground truth still accepts (overlap criterion), with the number the verifier drops.}
\end{table}

\begin{table}[H]
\centering
\caption{Ablation of the Event Layer}
\label{tab:abl}
\footnotesize
\setlength{\tabcolsep}{2.8pt}
\begin{tabular}{rr ccr ccr}
\toprule
& & \multicolumn{3}{c}{No helmet} & \multicolumn{3}{c}{No vest} \\
\cmidrule(lr){3-5}\cmidrule(lr){6-8}
$\tau$ & $w$, s & R & P & FA/h & R & P & FA/h \\
\midrule
0.3 & 0 & 0.63 & 0.98 & 8 & 0.64 & 0.75 & 139 \\
0.3 & 1 & \textbf{0.75} & 0.94 & 23 & 0.77 & 0.67 & 178 \\
0.3 & 2 & \textbf{0.75} & 0.94 & 23 & \textbf{0.79} & 0.68 & 163 \\
0.3 & 3 & 0.71 & 0.93 & 23 & \textbf{0.79} & 0.71 & 139 \\
0.4 & 0 & 0.59 & 0.98 & 8 & 0.66 & 0.72 & 163 \\
0.4 & 1 & 0.73 & 0.94 & 23 & 0.77 & 0.61 & 225 \\
0.4 & 2 & 0.71 & 0.92 & 31 & \textbf{0.79} & 0.64 & 194 \\
0.4 & 3 & 0.67 & 0.89 & 39 & \textbf{0.79} & 0.65 & 186 \\
0.5 & 0 & 0.55 & 0.97 & 8 & 0.66 & 0.68 & 186 \\
0.5 & 1 & 0.71 & 0.94 & 23 & 0.77 & 0.61 & 225 \\
0.5 & 2 & 0.71 & 0.93 & 23 & \textbf{0.79} & 0.60 & 225 \\
0.5 & 3 & 0.67 & 0.93 & 23 & \textbf{0.79} & 0.64 & 194 \\
\bottomrule
\end{tabular}
\tabnote{RF-DETR-M, $N=1$~s, all 36 clips. R / P / FA per hour.}
\end{table}

\begin{table}[H]
\centering
\caption{Analysed Frame Rate}
\label{tab:fps}
\footnotesize
\setlength{\tabcolsep}{2.8pt}
\begin{tabular}{l r ccr ccr}
\toprule
& & \multicolumn{3}{c}{No helmet} & \multicolumn{3}{c}{No vest} \\
\cmidrule(lr){3-5}\cmidrule(lr){6-8}
Model & frames/s & R & P & FA/h & R & P & FA/h \\
\midrule
\multirow{6}{*}{RF-DETR-M}
 & all (24--60) & 0.75 & 0.94 & 23 & 0.79 & 0.68 & 163 \\
 & 10 & 0.71 & 0.93 & 23 & 0.75 & 0.67 & 163 \\
 & 5  & 0.69 & 0.98 & 8  & 0.70 & 0.67 & 147 \\
 & 3  & 0.65 & 0.95 & 15 & 0.66 & 0.77 & 85 \\
 & 2  & 0.57 & 1.00 & 0  & 0.62 & 0.76 & 93 \\
 & 1  & 0.35 & 1.00 & 0  & 0.49 & 0.84 & 46 \\
\midrule
\multirow{6}{*}{YOLO11s}
 & all (24--60) & 0.63 & 0.86 & 54 & 0.72 & 0.58 & 248 \\
 & 10 & 0.61 & 0.95 & 15 & 0.68 & 0.59 & 217 \\
 & 5  & 0.63 & 1.00 & 0  & 0.62 & 0.60 & 194 \\
 & 3  & 0.49 & 1.00 & 0  & 0.57 & 0.69 & 116 \\
 & 2  & 0.47 & 1.00 & 0  & 0.58 & 0.74 & 93 \\
 & 1  & 0.33 & 1.00 & 0  & 0.42 & 0.78 & 54 \\
\bottomrule
\end{tabular}
\tabnote{All 36 clips; RF-DETR-M operating point, $\tau=0.3$, $w=2$~s, $N=1$~s, for both models; detector and tracker run on the analysed frames only.}
\end{table}

\begin{table}[H]
\centering
\caption{Causes of the False Alarms on Violation-Free Footage}
\label{tab:fa}
\footnotesize
\setlength{\tabcolsep}{2.8pt}
\begin{tabular}{lrr}
\toprule
Cause & No helmet & No vest \\
\midrule
Person partly in the frame (legs, arm, head cut off) & 4 & 15 \\
Close-up: box mostly a head & -- & 3 \\
Hi-vis shirt, hoodie or jacket instead of a vest & -- & 10 \\
Vest of atypical colour or on a bent-over worker & -- & 7 \\
Helmet seen from behind with a neck cover & 2 & -- \\
Blur, low light or low contrast & 2 & 6 \\
Occlusion (scaffolding, rebar) & -- & 3 \\
Clearly visible item missed & 0 & 3 \\
Uncertain & 0 & 2 \\
\midrule
Total false alarms & 8 & 49 \\
Real violations among the alarms & 3 & 1 \\
\bottomrule
\end{tabular}
\tabnote{Operating point. One cause per alarm, from a crop of the person at the alarm time.}
\end{table}

\begin{table}[H]
\centering
\caption{E6: Exact Answers by Type of Question}
\label{tab:qaintent}
\footnotesize
\setlength{\tabcolsep}{2.8pt}
\begin{tabular}{lrrrrrrr}
\toprule
& & \multicolumn{2}{c}{Qwen3-4B} & \multicolumn{2}{c}{Qwen3-14B} & \multicolumn{2}{c}{Phi-4-mini} \\
\cmidrule(lr){3-4}\cmidrule(lr){5-6}\cmidrule(lr){7-8}
Question & Asked & D & R & D & R & D & R \\
\midrule
One type at a camera & 24 & 18 & 24 & 17 & 24 & 10 & 15 \\
In a time window & 24 & 15 & 24 & 14 & 23 & 2 & 6 \\
After a given time & 24 & 9 & 23 & 11 & 23 & 2 & 8 \\
Longer than a limit & 24 & 5 & 22 & 5 & 23 & 1 & 16 \\
Shorter than a limit & 24 & 2 & 20 & 3 & 16 & 1 & 7 \\
The longest & 20 & 3 & 19 & 7 & 20 & 3 & 5 \\
The three longest & 11 & 0 & 11 & 1 & 5 & 0 & 1 \\
The first at a camera & 17 & 16 & 14 & 17 & 17 & 16 & 7 \\
All of one person & 24 & 24 & 24 & 24 & 24 & 21 & 16 \\
Protected intervals & 23 & 21 & 23 & 20 & 19 & 9 & 11 \\
Number at a camera & 24 & 13 & 23 & 16 & 23 & 11 & 12 \\
Cameras without a case & 24 & 0 & 23 & 5 & 23 & 0 & 1 \\
Both items missing & 12 & 5 & 0 & 4 & 0 & 2 & 0 \\
Not in the log & 24 & 24 & 19 & 24 & 20 & 19 & 3 \\
\midrule
All & 299 & 155 & 269 & 168 & 260 & 97 & 108 \\
\bottomrule
\end{tabular}
\tabnote{D: direct answer of the model; R: request with two-sided verification.}
\end{table}

\begin{table}[H]
\centering
\caption{False Alarms with Cooldown and Visibility Rule}
\label{tab:combo}
\footnotesize
\setlength{\tabcolsep}{2.8pt}
\resizebox{\linewidth}{!}{%
\begin{tabular}{llccc cc}
\toprule
& & \multicolumn{3}{c}{Benchmark} & \multicolumn{2}{c}{Violation-free footage} \\
\cmidrule(lr){3-5}\cmidrule(lr){6-7}
Type & Setting & R & FA/h & per person-h & FA/h & per person-h \\
\midrule
No helmet & Confirmation ($N=1$~s)  & 0.75 & 23  & 9  & 63 (0--124)    & 44 \\
          & + cooldown              & 0.73 & 23  & 9  & 31 (0--63)     & 22 \\
\midrule
No vest   & Confirmation ($N=1$~s)  & 0.79 & 163 & 65 & 313 (149--505) & 150 \\
          & + cooldown              & 0.79 & 139 & 56 & 217 (117--333) & 104 \\
          & + visibility rule       & 0.75 & 139 & 56 & 204 (77--387)  & 98 \\
          & + both                  & 0.75 & 124 & 50 & 140 (71--222)  & 67 \\
\bottomrule
\end{tabular}}
\tabnote{With a per-track cooldown of 30~s and, for vests, the visibility rule (RF-DETR-M). Benchmark: all 36 clips; footage: violation-free clips (28 for vests), 95\% clip-level bootstrap interval. Per person-hour: divided by the summed duration of the pipeline's person tracks.}
\end{table}

\begin{table}[H]
\centering
\caption{Time per Frame on One T4, ms (Batch 1)}
\label{tab:speed}
\footnotesize
\setlength{\tabcolsep}{2.8pt}
\resizebox{\linewidth}{!}{%
\begin{tabular}{lrrrl}
\toprule
Stage & FP32 & Autocast & TRT FP16 & Accuracy FP32 $\to$ TRT; cameras \\
\midrule
Person, RF-DETR-L       & 66.6 & --   & \textbf{12.2} & 11.3 $\to$ 11.5 people/frame \\
Helmet/head, RF-DETR-M  & 47.6 & 48.4 & \textbf{8.1}  & 0.636 / 0.448 $\to$ 0.636 / 0.447 \\
Vest, RF-DETR-M         & 40.1 & 29.1 & \textbf{7.9}  & 0.653 $\to$ 0.654 \\
Helmet/head, YOLO11s    & 11.2 & --   & \textbf{5.6}  & 0.611 / 0.493 $\to$ 0.611 / 0.493 \\
Vest, YOLO11s           & 11.0 & --   & \textbf{5.7}  & 0.585 $\to$ 0.584 \\
ByteTrack + event layer & 0.9  & --   & --            & \\
\midrule
Pipeline with RF-DETR   & 155  & --   & \textbf{29}   & 1 $\to$ 6 cameras at 5 fps \\
Pipeline with YOLO11s   & 90   & --   & \textbf{24}   & 2 $\to$ 7 cameras at 5 fps \\
\bottomrule
\end{tabular}}
\tabnote{PyTorch FP32, PyTorch autocast FP16 and TensorRT (TRT) FP16; AP$_{50:95}$ is on the full test split (helmet / head / vest).}
\end{table}

\clearpage

\begin{table*}[!t]
\centering
\caption{When the Verifier Keeps a Claim and the Scorer Counts It True}
\label{tab:criteria}
\footnotesize
\begin{tabular}{p{0.15\linewidth}>{\raggedright}p{0.37\linewidth}>{\raggedright\arraybackslash}p{0.38\linewidth}}
\toprule
Claim & Verifier keeps it if the log has & Scorer counts it true if the ground truth has \\
\midrule
Violation & a violation of the same track and type with both bounds within 0.6~s & an incident of that type of the
track's person overlapping the interval (as in E8) \\
Compliant & a protected interval of the track that contains the claim (within 0.6~s) & no incident of
the person overlapping the interval by more than 0.25~s \\
Count & exactly the listed tracks for that type, and the number equals their count & the listed tracks belong exactly
to the people with such an incident (all people for the person count), and the number equals their count \\
Sentence & a form of the grammar with the track, item, camera and times of the claim (else replaced) & -- \\
\bottomrule
\end{tabular}
\end{table*}

\begin{table*}[!t]
\centering
\caption{Annotation of the Video Benchmark and Its Validation}
\label{tab:ann}
\footnotesize
\begin{tabular}{llrrr}
\toprule
Check & Attribute & Cells & a1 & a2 \\
\midrule
\multirow{2}{*}{Agreement a1 vs a2 on our clips} & helmet & 2\,241 & \multicolumn{2}{c}{92.7\%, $\kappa=0.887$} \\
 & vest & 2\,241 & \multicolumn{2}{c}{95.2\%, $\kappa=0.910$} \\
\midrule
Hard Hat Workers (human labels): coverage & helmet & 300 & 91.3\% & 90.0\% \\
\quad accuracy on answered cells & helmet & & 98.9\% & 99.6\% \\
\quad recall of \emph{no helmet} & helmet & & 1.00 & 1.00 \\
\midrule
HardHat-Vest (derived reference): coverage & vest & 300 & 74.7\% & 74.3\% \\
\quad accuracy, raw reference & vest & & 92.0\% & 92.8\% \\
\quad accuracy, reference corrected (11 unlabelled vests) & vest & & 97.8\% & 98.6\% \\
\bottomrule
\end{tabular}
\tabnote{Two independent language-model runs (a1, a2) and their validation on human-labelled images. Coverage: share of cells answered \emph{yes}/\emph{no} (the rest \emph{unclear}); accuracy on the answered cells.}
\end{table*}

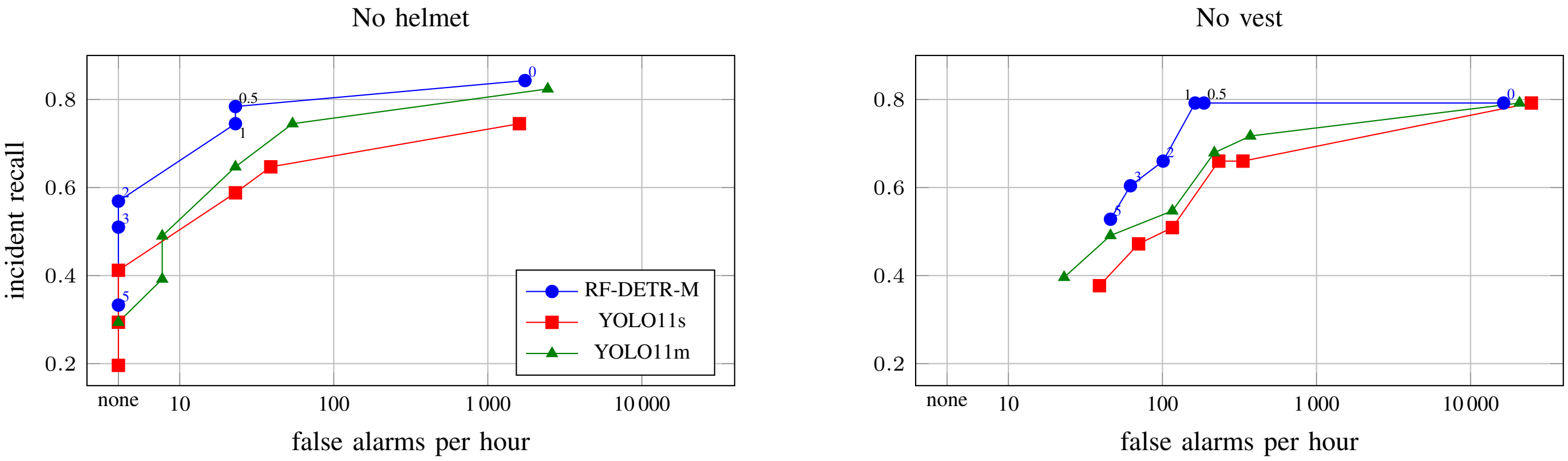
\begin{figure*}[!t]
\centering
\begin{tikzpicture}
\begin{axis}[width=0.5\linewidth, height=5.4cm, xmode=log, xmin=2.5, xmax=40000, ymin=0.15, ymax=0.9,
  xtick={4,10,100,1000,10000}, xticklabels={none,10,100,1\,000,10\,000}, xlabel={false alarms per hour},
  ylabel={incident recall}, grid=major, tick label style={font=\scriptsize}, label style={font=\small},
  legend style={font=\scriptsize, at={(0.97,0.03)}, anchor=south east}, nodes near coords, point meta=explicit symbolic,
  every node near coord/.style={font=\tiny, anchor=south west, inner sep=1pt}, title={\small No helmet}]
\addplot[blue, mark=*] coordinates {(1743,0.843)[0] (23,0.784)[] (23,0.745)[] (4,0.569)[2] (4,0.510)[3] (4,0.333)[5]};
\addplot[red, mark=square*] coordinates {(1603,0.745)[] (39,0.647)[] (23,0.588)[] (4,0.412)[] (4,0.294)[] (4,0.196)[]};
\addplot[green!50!black, mark=triangle*] coordinates {(2448,0.824)[] (54,0.745)[] (23,0.647)[] (7.7,0.490)[] (7.7,0.392)[] (4,0.294)[]};
\node[font=\tiny, anchor=south west, inner sep=1pt] at (axis cs:23,0.784) {0.5};
\node[font=\tiny, anchor=north west, inner sep=1pt] at (axis cs:23,0.745) {1};
\legend{RF-DETR-M, YOLO11s, YOLO11m}
\end{axis}
\end{tikzpicture}\hfill
\begin{tikzpicture}
\begin{axis}[width=0.5\linewidth, height=5.4cm, xmode=log, xmin=2.5, xmax=40000, ymin=0.15, ymax=0.9,
  xtick={4,10,100,1000,10000}, xticklabels={none,10,100,1\,000,10\,000}, xlabel={false alarms per hour},
  ylabel={}, grid=major, tick label style={font=\scriptsize}, label style={font=\small},
  legend style={font=\scriptsize, at={(0.97,0.03)}, anchor=south east}, nodes near coords, point meta=explicit symbolic,
  every node near coord/.style={font=\tiny, anchor=south west, inner sep=1pt}, title={\small No vest}]
\addplot[blue, mark=*] coordinates {(16396,0.792)[0] (186,0.792)[] (163,0.792)[] (101,0.660)[2] (62,0.604)[3] (46,0.528)[5]};
\addplot[red, mark=square*] coordinates {(24826,0.792)[] (333,0.660)[] (232,0.660)[] (116,0.509)[] (70,0.472)[] (39,0.377)[]};
\addplot[green!50!black, mark=triangle*] coordinates {(20782,0.792)[] (372,0.717)[] (217,0.679)[] (116,0.547)[] (46,0.491)[] (23,0.396)[]};
\node[font=\tiny, anchor=south west, inner sep=1pt] at (axis cs:186,0.792) {0.5};
\node[font=\tiny, anchor=south east, inner sep=1pt] at (axis cs:163,0.792) {1};
\end{axis}
\end{tikzpicture}
\caption{Recall against false alarms per hour as the confirmation time grows (labels: $N$ in seconds for RF-DETR-M;
the YOLO11 curves follow the same order; pooled test folds; YOLO11m, not in Table~\ref{tab:e2}, at its own
cross-validated $\tau$ and $w$). Confirmation of 0.5~s removes 97--99\% of the false alarms; RF-DETR-M has the higher recall at every $N>0$. Zero false alarms are plotted at the left edge.}
\label{fig:nsweep}
\end{figure*}

\begin{table*}[!t]
\centering
\caption{Grammar of the Accepted Sentences}
\label{tab:grammar}
\footnotesize
\begin{tabular}{L{0.17\linewidth}L{0.75\linewidth}}
\toprule
Part & Forms \\
\midrule
Sentence & subject [place] predicate interval [place]; \ interval subject [place] predicate [place]; \ place subject predicate interval \\
Subject & [person / worker] [on / in / at / with] track $i$; \ person / worker $i$ \\
Place & at / in / on / of [camera] $k$ \\
Interval & [for / during / throughout the [whole / entire / full] interval / period] [from] $a$ to / until $b$; \ between $a$ and $b$ \\
\midrule
Missing item & had / wore no \textsc{item}; \ was [seen] without \textsc{item}; \ was [seen] not wearing \textsc{item}; \ did not wear / have \textsc{item}; \ violated the \textsc{item} requirement / rule; \ had a no \textsc{item} violation \\
Event & the verb phrases of the schema entry, for example ``entered a restricted zone'' \\
Compliance & wore / had / was wearing / was seen with / was protected with / was compliant with \textsc{items}; \ was [fully] protected / compliant [(\textsc{items})]; \ after the interval: wearing \textsc{items} \\
\textsc{item} & a name from the schema entry, for example helmet, safety helmet, hard hat \\
\textsc{items} & every required item exactly once: [both] a helmet and a vest \\
\bottomrule
\end{tabular}
\tabnote{Brackets mark optional parts, slashes alternatives; $i$, $k$, $a$ and $b$ are compared with the claim. Upper and lower case, a final full stop and units (s, seconds) do not matter.}
\end{table*}

\begin{figure*}[!t]
\centering
\includegraphics[width=\linewidth]{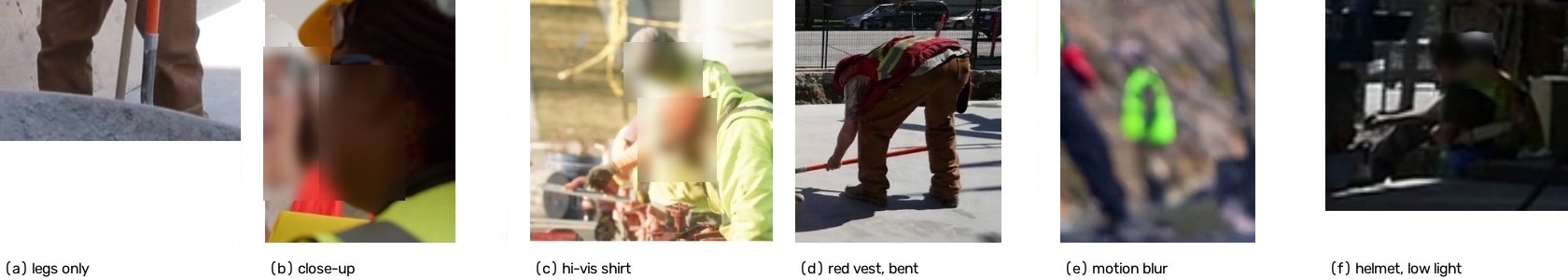}
\caption{Typical false alarms on violation-free footage (crops of the tracked person at the alarm time): (a) person only
partly in the frame, (b) close-up whose box is mostly a head, (c) hi-vis shirt instead of a vest, (d) red vest on a
bent-over worker, (e) motion blur, (f) helmet in low light. Frames from Pexels stock video; faces blurred.}
\label{fig:fa}
\end{figure*}

\begin{table*}[!t]
\centering
\caption{Two Camera Reports with the Verifier's Decisions}
\label{tab:example}
\footnotesize
\begin{tabular}{p{0.50\linewidth}p{0.18\linewidth}p{0.22\linewidth}}
\toprule
Claim (text and evidence) & Verifier & Why \\
\midrule
\multicolumn{3}{l}{\emph{Camera p36601732. Log: track 0 present 0.5--8.5; no violations; protected 0.5--8.5.}} \\
``Track 0 was seen wearing both a helmet and a vest for the entire interval from 0.5 to 8.5 seconds.'' compliant, track 0, 0.5--8.5 & kept & inside a protected interval \\
``One person was tracked in camera p36601732 during the entire duration.'' count persons, tracks [0], value 1 & kept & list and value match \\
``No person was seen without a helmet in camera p36601732.'' count no\_helmet, tracks [0], value 0 & \textbf{dropped} & wrong track list \\
``No person was seen without a vest in camera p36601732.'' count no\_vest, tracks [0], value 0 & \textbf{dropped} & wrong track list \\
\midrule
\multicolumn{3}{l}{\emph{Camera p5100046. Log: track 0 present 0.5--12.0; violation no\_vest of track 0 at 0.5--12.0.}} \\
``Track 0 at camera p5100046 violated the vest requirement from 0.5 to 12.0 seconds.'' violation, track 0, no\_vest, 0.5--12.0 & kept & matches the log \\
``One person at camera p5100046 was without a vest during the tracked period.'' count no\_vest, tracks [0], value 1 & kept & list and value match \\
``One person was tracked at camera p5100046 from 0.5 to 12.0 seconds.'' count persons, tracks [0], value 1 & kept & list and value match \\
``No compliant interval found at camera p5100046 for track 0.'' compliant, track 0, 0.5--12.0 & \textbf{dropped} & no protected interval \\
\bottomrule
\end{tabular}
\tabnote{Two camera reports written by Qwen3-4B from the ground-truth log, with the verifier's decisions (abridged JSON; times in seconds; the sentences of kept count claims are then written from the fields). The dropped claims show the two most frequent errors: counts of zero that list a track, and a compliant claim over a logged violation.}
\end{table*}

\end{document}